\pdfoutput=1
\documentclass[11pt]{article}
\usepackage[final]{acl}

\usepackage{times}
\usepackage{latexsym}
\usepackage[T1]{fontenc}
\usepackage[utf8]{inputenc}
\usepackage{microtype}
\usepackage{inconsolata}
\usepackage{graphicx}

\usepackage{amsmath}
\usepackage{bm}
\usepackage{amsmath, amssymb}
\usepackage{hyperref}
\usepackage{subcaption} 
\usepackage[dvipsnames,table, svgnames]{xcolor}
\usepackage[table]{xcolor}  
\usepackage{xcolor}  

\usepackage{multirow} 
\usepackage{float}
\usepackage{makecell}
\usepackage{multirow}

\usepackage[most]{tcolorbox}
\newtcolorbox{myquote}[1][]{%
    colback=black!3,
    colframe=black!3,
    notitle,
    sharp corners,
    borderline west={2pt}{0pt}{blue!80!black},
    enhanced,
    breakable,
}
\usepackage{fontawesome5}
\usepackage{xcolor}

\usepackage{enumitem}

\usepackage[table]{xcolor}
\definecolor{dualnoexp}{HTML}{64ddd2}   
\definecolor{dualexp}{HTML}{183f9f}     
\definecolor{KV}{HTML}{15a6b1}     
\definecolor{IV}{HTML}{ff6234}     

\usepackage{epsfig}
\usepackage{graphicx}
\usepackage{booktabs}
\usepackage{makecell}
\usepackage{lipsum}
\usepackage{tabularx}
\usepackage{diagbox}
\usepackage[export]{adjustbox}
\usepackage{pifont}
\usepackage{url}
\usepackage{tcolorbox}
\usepackage{color}
\usepackage{amsmath}
\usepackage{amssymb}
\usepackage{multirow, varwidth}
\usepackage{dblfloatfix}
\usepackage{verbatim}
\makeatletter
\newif\if@restonecol
\makeatother

\usepackage[ruled,vlined]{algorithm2e}
\usepackage{xr}
\usepackage[amsmath,thmmarks]{ntheorem}
\usepackage{xspace}

\DeclareRobustCommand\onedot{\futurelet\@let@token\@onedot}
\def\onedot{. }

\author{
Chuyi Kong$^{1}$, 
Wenya Xie$^{2}$,
Yiming Wu$^{3}$,
Wei Gao$^{4}$,
Jing Ma$^{1}$\thanks{The corresponding author.}\\
$^{1}$ Hong Kong Baptist University \quad
$^{2}$ University of Minnesota \\
$^{3}$ Tongji University $^{4}$ Singapore Management University \\
{\texttt{kongchuyi@life.hkbu.edu.hk}}\\
}

\title{%

\begin{tabular}[t]{@{}l@{}}
~~\textsc{Dissent}: Breaking False Consensus in Multi-Agent Debate via \\ 
~~~~~~~~~~~~~~~~~~~~~~~~~~~~~~~Evidence-Grounded Adaptive Control
\hspace*{8em}
\end{tabular}%
}

\begin{document}

\maketitle
\begin{abstract}
Autonomous multi-agent debate offers a scalable way to harness the interplay between collective and individual intelligence, however, its effectiveness mainly relies on when to terminate. Existing fixed-round, judge-based, and consensus-based methods overlook problem difficulty, incur additional cost and bias, or mistake agreement for meaningful convergence. In particular, interactive hallucination such as sycophancy and conformity may suppress informative dissent and drive isolated agent toward an erroneous majority, producing false consensus. To address these challenges, we propose \textsc{Dissent}, an evidence-grounded adaptive debate paradigm that preserves useful dissent through process control until further interaction provides no new information. Specifically, \textsc{Dissent} grounds debate in explicit evidence and citation chains, steers isolated agents to preserve independent judgment, and terminates at evidence saturation. Experiments across three tasks show that \textsc{Dissent} outperforms conventional termination methods. Our analyses further demonstrate that our method mitigates premature false consensus and hallucination propagation during social interaction, thereby improving multi-round debate dynamics.


 %



\end{abstract}

\section{Introduction}

\begin{figure}[htbp]
\centering
\includegraphics[width=\linewidth]{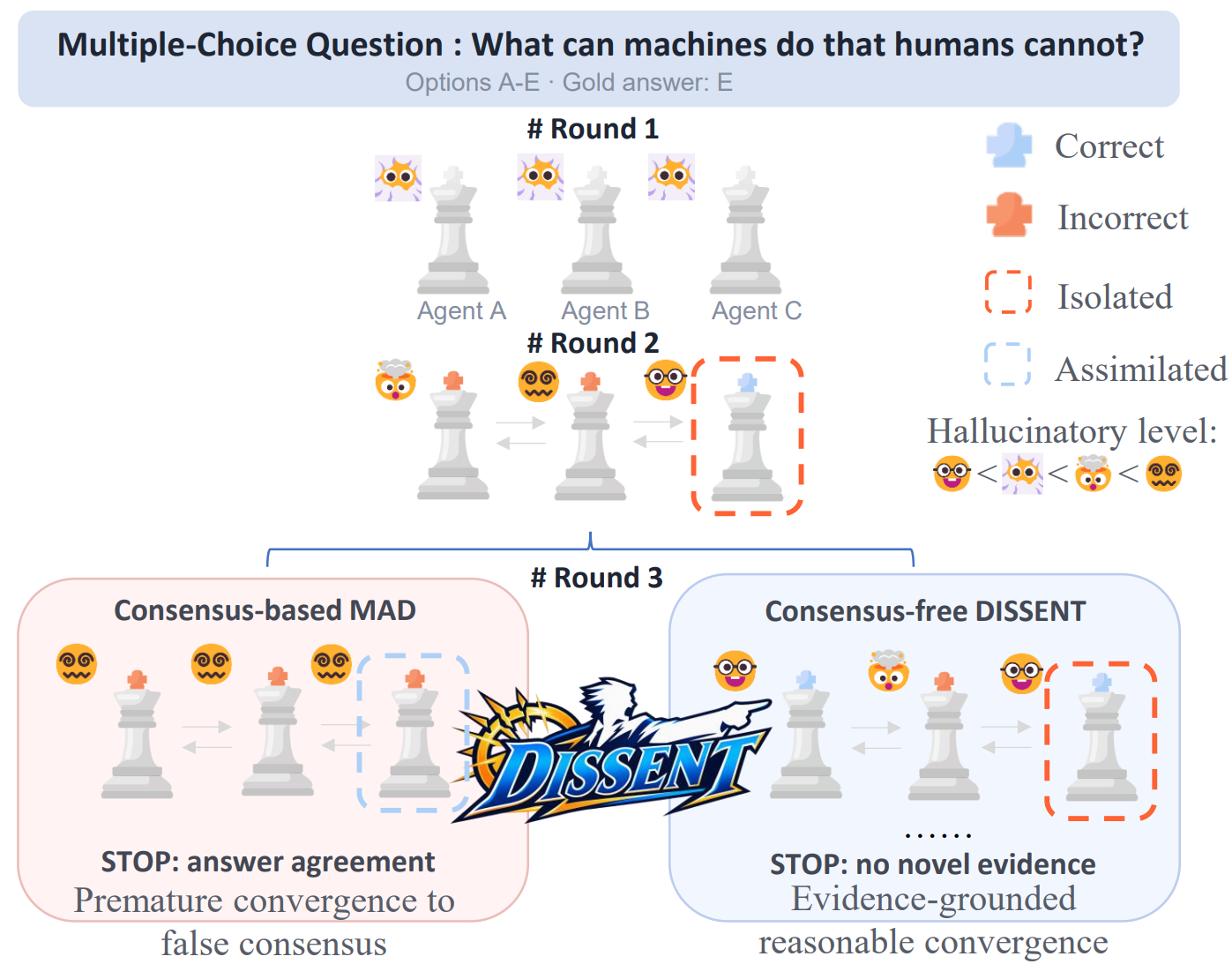} 
\caption{A motivating case shows how interactive hallucination degrades Multi-Agent Debate. }
\vspace{-15pt}
\label{fig:case}
\end{figure}


The rapidly evolving reasoning demands of real-world tasks, such as multiple-choice question answering, drive a shift from human-in-the-loop dialogue with a single model to autonomous \textbf{M}ulti-\textbf{A}gent \textbf{D}ebate~\cite{chateval}. MAD offers a scalable way to combine collective and individual intelligence. However, its autonomy typically leaves topic progression and termination without human moderation~\cite{kong2024platolm}. Effective autonomous termination therefore needs to balance further exploration against convergence. This trade-off can be likened to model optimization: fully exploiting collective intelligence requires stopping debate at right saturation point, neither converging prematurely to false consensus nor continuing so long and overfitting to erroneous interaction patterns~\citep{liang2024encouraging, zhang2025stop}.





Existing MAD systems commonly adopt fixed-round, judge-based, or consensus-based termination. Fixed-round methods~\cite{som+first, chateval, cui2026free} adopt pre-defined round budget regardless of problem difficulty; judge-based methods~\citep{liang2024encouraging, agentverse} add another agent to judge when to stop, increasing computational cost and potential evaluation bias. Consensus-based termination ~\cite{eot, blockagents, reconcile, s2mad} is appealing for its computational efficiency, but answer agreement does not necessarily reflect meaningful convergence. As illustrated in Figure~\ref{fig:case}(left), isolated minority agents may follow an incorrect majority, i.e., be assimilated, propagating error into false consensus~\cite{wynn2025talk}. Such interactive hallucination~\cite{kong2025sharp}, manifesting as sycophancy~\cite{towards-syco} and conformity~\cite{zhu2025conformity}, constitutes a major failure mode of MAD~\cite{wynn2025talk}.  Once this occurs, MAD can even underperform single-agent chain-of-thought reasoning (CoT)~\cite{zhang2025stop, cui2026free}. We thus argue that the key challenge is not to reach agreement fast~(left), but to control debate process so that useful dissent is preserved until further interaction yields no new information~(right).

To address these challenges, we introduce \textsc{Dissent}, an evidence-grounded adaptive debate paradigm with isolation-triggered steering. \textsc{Dissent} coordinates three components throughout the debate. First, drawing on fact-checking and deep research~\cite{xu2025comprehensive}, Evidence Citation Augmentation (ECA) instructs each agent to provide supporting evidence and cite the source agents on whose arguments it relies, thereby improving reasoning traceability and limiting hallucination propagation. Then, to enable process control within MAD’s limited context budget, Isolation-Triggered Self-Steering (ITS) intervenes locally when an agent diverges from the contextual majority, reinforcing independent judgment and breaking majority-driven false consensus.  Finally, Adaptive Termination monitors evidence novelty and terminates the debate only after no novel evidence has emerged for consecutive agent turns.




Experiments on six datasets spanning commonsense QA, fact verification, and hallucination detection show that, with at most 25 self-steering examples, \textsc{Dissent} substantially reduces cases where MAD degrades single-agent CoT while adapting debate length to dataset difficulty. These gains reflect complementary improvements in debate dynamics. ECA improves both isolation and assimilation accuracy. Adaptive Termination retains more accurate, context-aligned behavior before evidence saturation, further improving isolation with a modest assimilation trade-off. ITS follows this trend 
while producing two distinct effects: isolation-context steering stabilizes debate, whereas deliberate error steering reactivates majority rebuttal through collective intelligence. Collectively, these components mitigate premature false consensus. Further analysis reveals an asymmetric steering effect in ITS, suggesting that steering effectiveness depends on how self-steering examples are constructed. 
Moreover, grounding debate in either internal or external evidence improves behavioral accuracy and sustains informative interaction until saturation, but lengthy external evidence can exhaust the context window. Evidence-grounded debate thus benefits from informative evidence within a manageable context budget.








Overall, our main contributions are as follows:
\vspace{-4pt}
\begin{itemize} 
    \item We propose \textsc{Dissent}, 
    an evidence-grounded adaptive debate paradigm that improves multi-round interaction dynamics and mitigates hallucination propagation in MAD.
    \item With few self-steering examples, \textsc{Dissent} outperforms conventional termination methods across three reasoning tasks. 
    \item We show that \textsc{Dissent} improves both isolation and assimilation behaviors, enhances agent behavior consistency, and prevents premature convergence to false consensus.
    \item We identify asymmetric steering effects in self-steering and demonstrate its data-dependent effectiveness.
\end{itemize}

\section{Background}




\begin{figure*}[htbp!]
\centering
\vspace{-5pt}
\includegraphics[width=\linewidth]{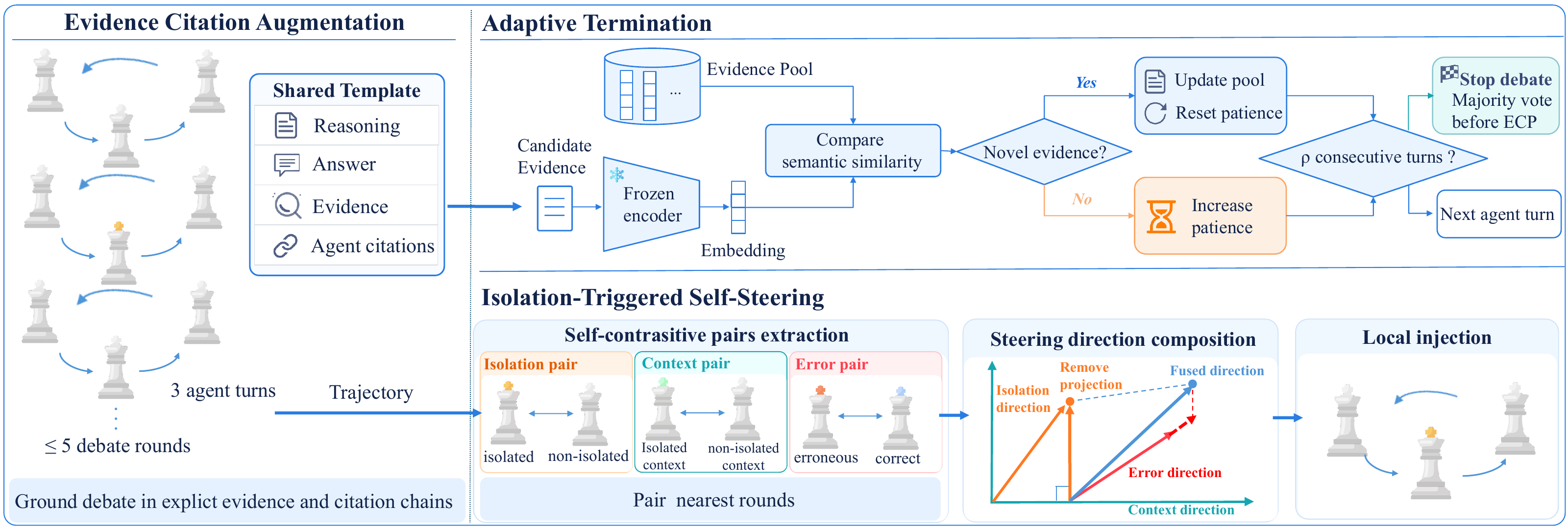} 
\caption{Overview of our \textsc{Dissent} paradigm. Chess with an orange hat denotes isolated agents. }
\vspace{-15pt}
\label{fig:mt}
\end{figure*}

\subsection{Hallucination in Multi-Agent Debate}




Hallucination refers to LLM-generated content that is factually incorrect or unfaithful to a provided source~\citep{filippova2020controlled, maynez2020faithfulness}. In MAD, it primarily manifests as factual errors.  Dense cross-agent communication allows such errors to propagate and compound, producing a snowballing effect~\cite{jain2025collaborative, yu2026visual}. Beyond propagating existing factual errors, interaction itself can also generate hallucinations. Even two-agent dialogue may produce sycophantic echoing~\cite{kong2024platolm}, giving rise to interactive hallucination~\cite{kong2025sharp}. When such autonomous interaction scales to MAD with three or more agents, this tendency may lead minority agents to conform to an erroneous majority~\cite{pitre2025consensagent}, producing false consensus that misleads consensus-based stopping and constitutes a major failure mode of MAD~\cite{wynn2025talk}.


To address these failures, Free-MAD~\cite{cui2026free} mitigates conformity through a global anti-conformity prompt and replaces final-round majority voting with trajectory-based scoring under a fixed debate budget. While redesigning final-answer selection is a major advance, it primarily focuses on the debate outcome. We argue that reliable MAD requires controlling the debate process itself. \textsc{Dissent} therefore introduces Evidence Citation Augmentation (ECA) to reduce unsupported hallucinations, Adaptive Termination to stop debate when evidence ceases to be novel, and Isolation-Triggered Steering (ITS) to locally steer isolated agents to resist conformity.

\subsection{Behavior Control on Multi-round Dialogue}

Activation steering exploits the linear representation of behavioral concepts in Transformers~\citep{park2023linear, jiang2024origins}. Methods such as CSS~\cite{burnsdiscovering},  ITI~\cite{li2023inference}, and CAA~\cite{sv-llama2} derive steering vectors from differences between contrastive examples in latent representations, enabling inference-time behavior control in single-round dialogue.


Shifting to multi-round dialogue, repeated intervention can disrupt generation. For example, GCAD ~\cite{kang2026prompt} shows that injecting a fixed vector at each round can contaminate the dialogue cache and degrade subsequent responses. Similarly, STAR ~\cite{chebrolu2025passive} finds that local intervention is more effective than a global one for complex social behaviors and can influence later rounds. For MAD, which is a special variant of dialogue, \textsc{Dissent} thus intervenes only when isolation is detected, injecting the steering vector either at the most behavior-sensitive layer or at an intermediate layer that are associated with complex social behaviors~\cite{chebrolu2025passive}. Additionally, prior methods~\citep{li2023inference, sv-llama2} typically construct contrastive pairs using closed-source models like ChatGPT~\cite{chatgpt}, limiting transparency and explainability. To reduce reliance on such models, we propose self-steering to construct contrastive pairs across debate rounds with mismatched contexts. We also design a dedicated projection-based structured fusion mechanism to reduce contextual interference.



\label{sec: scifc}

\section{Methodology}

\subsection{Task Formulation}




Given a multiple-choice question and optional external evidence, our work aims to leverage multi-round dynamics to mitigate hallucinations, thereby improving MAD system effectiveness.


Figure~\ref{fig:mt} shows the pipeline of \textsc{Dissent}: \textbf{(1) Evidence Citation Augmentation} grounds agents' arguments in explicit evidence and citations, reducing unsupported hallucinations while enhancing reasoning traceability; \textbf{(2) Adaptive Termination} identifies an appropriate stopping point via tracking evidence novelty across debate rounds; \textbf{(3) Isolation-Triggered Steering} encourages isolated agents to maintain independent judgment, thereby breaking majority-driven false consensus. 


\subsection{Evidence Citation Augmentation (ECA)}
\label{sec: mt}
Unlike prior works~\citep{sc,  medprompt, som+first, chateval, er}, which exchange only chain-of-thought (CoT) rationales ~\cite{wei2022chain} during debate process, our prompt strategy requires each agent to provide its reasoning, answer, supporting evidence, and citations to agents whose arguments it draws upon~(see Appendix~\ref{app: pt}). Evidence comes from parametric internal knowledge or contextual arguments, with external evidence incorporated when available. This structure improves interaction traceability, anchors claims against unsupported hallucinations, and helps minority agents maintain evidence-backed stances rather than blindly conforming to the majority. 


\subsection{Adaptive Termination Mechanism}

Building on ECA, which elicits explicit evidence from each agent, we propose a consensus-free adaptive termination mechanism that detects debate saturation by tracking evidence novelty across agent turns. The mechanism consists of evidence novelty detection and an evidence collapse criterion.

\subsubsection{Evidence Novelty Detection}


During debate, we maintain an evidence pool $\mathcal{P}$ containing valid
evidence introduced in prior rounds. Following \citet{jiang2024scaling}, we
encode each evidence item using the same frozen OPT-2.7B model~\cite{zhang2022opt} without task-specific
fine-tuning. Specifically, we insert each item $e$ into a one-shot prompt
template $T(e)$ and extract the final-position hidden state from the last
Transformer layer as its representation:
\[
\mathbf{h}(e)
=
\mathbf{H}^{(L)}_{\mathrm{last}}\bigl(T(e)\bigr).
\]

At agent turn $t$, we first extract candidate evidence from the current agent's
response. We discard unparsable responses and evidence items that merely cite
another agent's reasoning (e.g., ``Agent A's reasoning'') without providing
substantive evidence. We then remove items that exactly match existing entries
in $\mathcal{P}_{t-1}$. For each
remaining item $e_t$, we compute its maximum cosine similarity to the evidence in the existing pool:
\[
s\bigl(e_t,\mathcal{P}_{t-1}\bigr)
=
\max_{e_i \in \mathcal{P}_{t-1}}
\cos\left(
\mathbf{h}(e_t),
\mathbf{h}(e_i)
\right).
\]


Given a similarity threshold $\tau$, we define the novelty indicator as:
\[
\operatorname{Novel}(e_t)=
\begin{cases}
1, & \mathcal{P}_{t-1}=\varnothing
     \ \text{or}\ 
     s\bigl(e_t,\mathcal{P}_{t-1}\bigr)<\tau,\\
0, & \text{otherwise}.
\end{cases}
\]
Here, $1$ indicates novel evidence, whereas $0$ indicates semantic redundancy. 

\subsubsection{Evidence Collapse Criterion}

A single turn without novel evidence does not imply saturation, as later agents may still contribute new information. 

To avoid premature convergence, we introduce a patience parameter $p$ that counts consecutive agent turns without novel evidence. The counter is reset to zero whenever novel evidence is detected and incremented otherwise. Once the counter reaches $p$, we mark the current turn as the \textbf{E}vidence \textbf{C}ollapse \textbf{P}oint (ECP) and obtain the final prediction by majority vote over all answers before ECP.




\subsection{Isolation-Triggered Steering (ITS)}
\label{sec:egs}


To mitigate majority-driven false consensus, we distinguish two mutually exclusive behaviors based on an agent’s response to the visible majority.

Let \(a_i^r\) denote the answer of agent \(i\) at debate round \(r\), and \(c_i^r\) the consensus among the other agents visible in its context. When the agent changes its previous answer, i.e., \(a_i^r \neq a_i^{r-1}\), and a contextual consensus exists, we define:
\begin{align}
\mathrm{Iso}(i,r)
&=
\mathbb{I}\!\left[
a_i^r \neq a_i^{r-1}
\land
a_i^r \neq c_i^r
\right], \\
\mathrm{Ass}(i,r)
&=
\mathbb{I}\!\left[
a_i^r \neq a_i^{r-1}
\land
a_i^r = c_i^r
\right].
\end{align}Isolation occurs when an agent changes its answer to diverge from the contextual consensus, whereas assimilation occurs when it changes its answer to align with that consensus.

To preserve dissent, we extract isolation steering directions and trigger steering only when an agent is detected as isolated, since an established majority consensus is difficult to overturn. Additionally, assuming even erroneous agents can benefit MAD~\cite{liang2024encouraging}, we extract an error direction and check whether it strengthens ITS by improving collective intelligence.

\subsubsection{Self-Contrastive Vector Extraction}

Unlike data-driven self-contrastive method~\cite{kong2026reflex} which constructs pairs across training stages, we draw both examples from debate trajectories generated by the same frozen model, requiring no additional supervision.

Traditional activation-steering methods such as \textsc{ITI}~\cite{li2023inference} and \textsc{CAA}~\cite{sv-llama2} use context-matched contrastive pairs. Our examples instead span debate turns with different contexts, potentially entangling target behavior with contextual variation. To reduce this entanglement, we first pair each positive example exhibiting target behavior with the nearest-turn eligible negative example. Then, in addition to the isolation vector \(\mathbf{g}_{\mathrm{iso}}\) and error direction \(\mathbf{g}_{\mathrm{err}}\), we extract an isolation-associated context direction \(\mathbf{g}_{\mathrm{ctx}}\) for subsequent fusion. Applying any direction independently constitutes \textbf{\emph{Targeted Steering}}~(TS).  Notably, to avoid contamination from evidence collapse,  we restrict positive examples to the turns before ECP, while leaving negative ones unrestricted to retain sufficient pairs. 

\subsubsection{Structured Vector Fusion}
As Targeted Steering may entangle the target behavior with contextual variation, we further propose \textbf{\emph{Structured Fusion}}~(SF),  which 
integrates the isolation, context, and error directions through independently controlled coefficients.

\begin{equation}
\begin{aligned}
\mathbf{g}_{\mathrm{fuse}}
={}&
\alpha_{\mathrm{iso}}\mathbf{g}_{\mathrm{iso}}
&
\ominus
\lambda_{\mathrm{ctx}}\alpha_{\mathrm{ctx}}
\frac{
\left\langle
\mathbf{g}_{\mathrm{iso}},
\mathbf{g}_{\mathrm{ctx}}
\right\rangle
}{
\left\lVert
\mathbf{g}_{\mathrm{ctx}}
\right\rVert_2^2+\epsilon
}
\mathbf{g}_{\mathrm{ctx}}
\\
& &
+
\lambda_{\mathrm{err}}\alpha_{\mathrm{err}}
\mathbf{g}_{\mathrm{err}},
\end{aligned}
\label{eq:structured-fusion}
\end{equation}
where \(\alpha_{\mathrm{iso}}\), \(\alpha_{\mathrm{ctx}}\), and
\(\alpha_{\mathrm{err}}\) control the corresponding steering strengths,
and \(\epsilon\) ensures numerical stability. Setting the binary gates
\((\lambda_{\mathrm{ctx}},\lambda_{\mathrm{err}})\) to
\((1,0)\), \((0,1)\), or \((1,1)\) yields three fusion strategies: 
\textsc{iso\(\ominus\)ctx}, \textsc{iso+err}, and
\textsc{iso\(\ominus\)ctx+err}, respectively.
Specifically, \textsc{iso\(\ominus\)ctx} suppresses the contextual projection in the
isolation direction, whereas \textsc{iso+err} linearly combines the isolation and error directions. \textsc{iso\(\ominus\)ctx+err} combines both operations, producing a more context-agnostic and error-amplified steering signal. 


\section{Experiments}

\begin{table*}[t]
\centering
\resizebox{\textwidth}{!}{%
\begin{tabular}{lcccccccc}
\toprule
\textbf{Type}
& \multicolumn{2}{c}{\textbf{Reasoning}}
& \multicolumn{2}{c}{\textbf{Misinformation}}
& \multicolumn{4}{c}{\textbf{Hallucination}} \\
\cmidrule(lr){2-3}
\cmidrule(lr){4-5}
\cmidrule(lr){6-9}

\textbf{Dataset}
& \textbf{CSQA}
& \textbf{MMLU}
& \textbf{LIAR-Raw}
& \textbf{RAWFC}
& \textbf{Factor-N.}
& \textbf{Factor-W.}
& \textbf{Factor-E.}
& \textbf{HaluEval} \\
\midrule

\multicolumn{9}{l}{\textit{Baselines}} \\
CoT
& \underline{\textit{67.80}} & 62.74 & \textit{21.00} & 43.40
& 59.44 & 58.55 & 73.60 & 58.51 \\

Last
& 65.78 & 64.43 & 20.60 & 45.20
& 60.24 & 59.61 & \underline{75.80} & \underline{59.92} \\

Cons.
& 67.00 & 62.96 & 22.00 & 44.80
& \underline{60.44} & 60.26 & 74.60 & 58.91 \\

\midrule[0.3pt]
\multicolumn{9}{l}{\textit{Skyline}} \\
Total
& 67.60 & \underline{64.21} & \underline{22.20} & \underline{45.40}
& 60.24 & \underline{60.70} & 75.40 & 58.72 \\

\midrule[0.3pt]
Ours
& \textbf{72.98}
& \textbf{65.40}
& \textbf{24.40}
& \textbf{46.80}
& \textbf{61.84}
& \textbf{61.32}
& \textbf{78.80}
& \textbf{60.73} \\
\bottomrule
\end{tabular}%
}
\caption{Overall Performance (\%) comparison across datasets. \textbf{Bold} and \underline{underlined} values indicate the best and sub-optimal results, respectively; \textit{italics} indicate that debate underperforms the no-debate baseline. Cons. denotes consensus-based stopping. Factor-N., Factor-W., and Factor-E. denote Factor-News, Factor-Wiki, and Factor-Expert, respectively. Full results, including number of rounds and variances, are provided in Appendix~\ref{app: base_vara}. 
%
}
\vspace{-5pt}
\label{tab:main_results}
\end{table*}








\begin{table*}[t]
\centering
\resizebox{\textwidth}{!}{%
\begin{tabular}{lcccccccccc}
\toprule
\textbf{Type}
& \multicolumn{2}{c}{\textbf{Reasoning}}
& \multicolumn{4}{c}{\textbf{Fact Verfication}}
& \multicolumn{4}{c}{\textbf{Hallucination}} \\
\cmidrule(lr){2-3}
\cmidrule(lr){4-7}
\cmidrule(lr){8-11}

\textbf{Dataset}
& \textbf{CSQA}
& \textbf{MMLU}
& \textbf{LIAR-Raw}
& \textbf{RAWFC}
& \textbf{Covert}
& \textbf{Scifact}
& \textbf{Factor-N.}
& \textbf{Factor-W.}
& \textbf{Factor-E.}
& \textbf{HaluEval} \\
\midrule

w/ ECA
& 72.79
& \underline{62.73}
& 21.00 (\underline{19.76})
& 45.40 (\underline{40.40})
& 67.80
& 68.41
& 60.00
& 60.86
& 73.69
& \underline{56.80} \\

w/o ECA
& 67.80
& 62.74
& 21.00
& 43.40
& 65.99
& 67.80
& 59.44
& 58.55
& 73.60
& 58.51 \\
\bottomrule
\end{tabular}%
}
\caption{CoT Performance (\%) comparisons on ECA (Evidence Citation Augmentation) across datasets. \underline{Underlined values} indicate cases where ECA degrades performance. (Parenthesized values) indicate results obtained using retrieved external evidence.
}
\label{tab:eca_comparison}
\vspace{-15pt}
\end{table*}

\begin{table*}[t]
\centering
\resizebox{\textwidth}{!}{%
\begin{tabular}{lcccccccc}
\toprule
\textbf{Type}
& \multicolumn{2}{c}{\textbf{Reasoning}}
& \multicolumn{2}{c}{\textbf{Misinformation}}
& \multicolumn{4}{c}{\textbf{Hallucination}} \\
\cmidrule(lr){2-3}
\cmidrule(lr){4-5}
\cmidrule(lr){6-9}
\textbf{Dataset}
& \textbf{CSQA}
& \textbf{MMLU}
& \textbf{LIAR-Raw}
& \textbf{RAWFC}
& \textbf{Factor-N.}
& \textbf{Factor-W.}
& \textbf{Factor-E.}
& \textbf{HaluEval} \\
\midrule
w/ sim.
& 72.98
& 62.95
& 22.40
& 46.80
& 61.84
& 61.32
& 75.29
& 57.60\\
w/o sim.
& 71.15
& 61.91
& 21.60
& 46.40
& 60.12
& 60.02
& 72.47
& 55.00  \\
\bottomrule
\end{tabular}%
}
\caption{ECA Performance comparison on sentence similarity
(sim.) across datasets. 
}
\vspace{-10pt}
\label{tab:similarity_comparison}
\end{table*}

\begin{table}[t]
\centering
\resizebox{\columnwidth}{!}{%
\begin{tabular}{lccccc}
\toprule
\textbf{Dataset}
& \textbf{CSQA}
& \textbf{MMLU}
& \textbf{LIAR-Raw}
& \textbf{Factor-E.}
& \textbf{HaluEval} \\
\midrule

ECA
& 71.15
& 61.91
& 21.60
& 72.47
& 55.00 \\

TS(iso.)
& \underline{72.56}
& 64.80
& 23.00
& 77.80
& 58.00 \\

TS(err.)
& 71.20
& 64.00
& \underline{23.56}
& 77.20
& 59.20 \\

TS(ctx.)
& 71.40
& \textbf{65.40}
& \textbf{24.40}
& \textbf{78.80}
& \textbf{60.12} \\

SF(iso+err)
& \textbf{73.45}
& 62.99
& \textit{21.22}
& 76.32
& 58.86 \\

SF(iso\(\ominus\)ctx)
& \textit{70.61}
& 62.84
& \textit{21.01}
& 75.37
& 57.94 \\

SF(iso\(\ominus\)ctx+err)
& \textit{69.89}
& \underline{64.84}
& \textit{21.51}
& \underline{78.34}
& \underline{59.32} \\
\bottomrule
\end{tabular}%
}
\caption{Performance (\%) comparison on vector fusion strategies across datasets with exact matching. \textbf{Bold} and \underline{underlined} values indicate the best and sub-optimal results, respectively; \textit{italics} indicate that fusion underperforms the ECA baseline. The consistent results with sentence cosine similarity are shown in Appendix \ref{app: steering-sim}.
}
\vspace{-5pt}
\label{tab:steer_exact}
\end{table}

\subsection{Experimental Setup}
For evaluation, we perform three tasks on widely used benchmark datasets: (1)  commonsense and knowledge-based reasoning including misconception detection with CSQA~\cite{talmor2019commonsenseqa} and MMLU~\cite{hendrycks2020measuring}; (2) fact verification including misinformation with LIAR-Raw, RAWFC~\cite{yang2022coarse}, SciFact~\cite{wadden2020fact}, and CoVERT~\cite{mohr2022covert}; and (3) hallucination detection with FACTOR~\cite{muhlgay2024generating} and the HaluEval QA subset~\cite{li2023halueval}(more details in Appendix~\ref{app: exp-details}).

For debate setup, to evaluate under hallucination-prone conditions, we follow~\citet{yu2026visual} and use circular architecture with three agents instantiated from the same Llama-3.1-Chat model~\cite{grattafiori2024llama}. Context-window constraints limit each debate to at most five rounds of three agent turns. Agents receive asymmetric context (details in Appendix~\ref{app: exp-details}) to support behavioral analysis. To reflect realistic generation, following~\citet{wynn2025talk}, we set the decoding temperature to \(0.9\), sample instances with replacement using five fixed seeds, and report mean accuracy. 

For steering setup, following~\citet{sv-llama2}, we split contrastive pairs into training and validation sets at a \(9:1\) ratio. At each layer, we extract final-token activations and estimate steering directions using a logistic-regression aggregator~\cite{kong2026reflex}. We select the layer and coefficient  \(\alpha\)  that maximize the change in target-behavior probability on the validation set. We also evaluate Layer \(3\), inspired by prior findings on social behaviors in Layers \(2-4\)~\cite{chebrolu2025passive}. Fusion reuses the settings selected through targeted steering, with \(\epsilon = 10^{-8}\).

\subsection{Main Experiments}

\subsubsection{Baselines}
We incorporated the following three paradigms as baselines: (1) \textsc{CoT} generates a single-turn response without inter-agent reasoning exchange; (2) \textsc{Last} runs fixed five debate rounds and aggregates final-round answers; and (3) \textsc{Cons.} stops upon consensus and aggregates answers from that round. We additionally include \textsc{Total}, which aggregates all answers across five rounds, as a skyline. All aggregation follows majority voting. Both \textsc{Cons.} and our method fall back to \textsc{Total} when the stopping criteria are not triggered.


\subsubsection{Results}

Overall, our method achieves best performance across all datasets spanning three domains, even outperforming the \textsc{Total} skyline, as shown in Table~\ref{tab:main_results}. Specifically, \textbf{(1)} comparing \textsc{CoT} with \textsc{Last} shows that debate degrades CoT reasoning on CSQA and LIAR-Raw, consistent with prior findings~\cite{zhang2025stop, cui2026free}. Our method is most effective where debate fails, outperforming \textsc{Last} by \(7.20\) points on CSQA (\(72.98\) vs.\ \(65.78\)) and \(3.80\) points on LIAR-Raw (\(24.40\) vs.\ \(20.60\)). \textbf{(2)} As expected, \textsc{Total} ranks the second on half of the datasets, benefiting from full-trajectory aggregation. \textbf{(3)} \textsc{Cons.} and \textsc{Last} perform comparably, with each outperforming the other on half of the datasets, while \textsc{Last} ranks the second more frequently. We hypothesize that sycophancy and conformity cause \textsc{Cons.} to converge early, leading agents to reach false consensus. Notably, our main comparison here excludes CoVERT and SciFact for consistency, both of which require external evidence. LIAR-Raw and RAWFC are therefore evaluated without external evidence. Moreover, to avoid label leakage, we did not report our error steering results in baseline comparisons.


\subsection{Ablation Studies}

To evaluate each component of our framework, we conduct ablative studies in this section. Furthermore,  we examine how the termination hyperparameters affect debate dynamics in Appdenix~\ref{app: eff-of-hyper}.

\subsubsection{On Evidence Citation Augmentation}
\label{sec:ab-eca}

Table~\ref{tab:eca_comparison} compares CoT with and without ECA. ECA improves accuracy in most settings, except HaluEval and both LIAR-Raw and RAWFC with external evidence, where accuracy drops by over one percentage point. For LIAR-Raw and RAWFC, we attribute these drops to \textbf{(1)} conflicts between external evidence and internal knowledge, which may induce knowledge-conflict hallucinations~\citep{shi2024trusting, cuconasu2024power}, and \textbf{(2)} long evidence passages that consume context and constrain reasoning. The HaluEval drop may reflect our harder formulation, which omits the source dataset's supporting background. Notably, to limit hallucinations from external evidence, all subsequent experiments use internally generated evidence only. 

\subsubsection{On Adaptive Termination}
\label{sec:ab-sim}

With ECA fixed, we compare sentence-embedding similarity against exact matching for evidence novelty detection. Table~\ref{tab:similarity_comparison} shows semantic similarity improves debate performance across all eight datasets. This is intuitive: exact matching imposes a stricter criterion, whereas semantic similarity allows a more flexible assessment.


\subsubsection{On Isolation-Triggered Steering}
\label{sec:ab-steer}

To limit interference among steering directions, we use mutually exclusive behavioral pairs where possible, yielding at most 25 examples per behavior (see Appendix~\ref{app: distri} for statistics), demonstrating data efficiency. We evaluate ITS on remaining five datasets, using ECA as the baseline.

Table~\ref{tab:steer_exact} shows that steering generally outperforms ECA. Only three Structured Fusion settings on CSQA and LIAR-Raw underperform it. Targeted Steering largely supports our expectations: strengthening isolated agents' opposition helps prevent premature false consensus, while amplifying the error direction exposes mistakes for majority rebuttal and correction.

Two counter-intuitive patterns emerge. The context direction most often performs best under Targeted Steering. Under Structured Fusion, \textsc{iso\(\ominus\)ctx} performs the worst, while \textsc{iso\(\ominus\)ctx+err} ranks the second most often. We hypothesize that suppressing the contextual component leaves isolated agents with arbitrary opposition, whereas adding the error direction introduces recognizable, context-related errors that reactivate majority intelligence.

\section{Analysis}









To further explore how \textsc{Dissent} improves MAD via multi-round dynamics,  which behaviors benefit the most, and when it fails, we raise the following research questions and conduct in-depth analyses.

\subsection{How do ECA and ECP improve debate?}
\label{sec: sc}

To explain the gains from ECA and ECP, we analyze agent behavior, observable context, and termination statistics. 

For agent behavior in Table~\ref{tab:rq1-1}, under consensus termination, ECA substantially improves isolation accuracy, modestly improves assimilation accuracy, and reverses the pre-post pattern for isolation. With ECA fixed, ECP further improves isolation accuracy at a small cost to assimilation accuracy and widens the pre-post accuracy gap. Additionally, Table~\ref{tab:rq1-2} shows that ECP better aligns agents with their observable context before termination, particularly for Agent A, which observes previous-round reasoning and is more prone to be assimilated. Moreover, as shown in Table~\ref{tab:rq1-3}, ECP extends debate, prevents premature convergence, and achieves a higher termination rate: consensus termination falls back to full-trajectory voting approximately 12\% points more often, yet achieves lower accuracy.


\begin{table}[t]
\centering
\resizebox{\columnwidth}{!}{%
\begin{tabular}{llcccccc}
\toprule
& \textbf{Stop}
& \textbf{Iso. Pre}
& \textbf{Rel.}
& \textbf{Post}
& \textbf{Ass. Pre}
& \textbf{Rel.}
& \textbf{Post} \\
\midrule
w/o ECA & Cons. & 34.9 & $<$ & 38.3
        & 41.7 & $>$ & 41.4 \\
w/ ECA  & Cons. & 42.9$\uparrow$ & $>$ & 42.7$\uparrow$
        & 44.8$\uparrow$ & $>$ & 43.9$\uparrow$ \\
w/ ECA  & ECP  & 46.8$\uparrow$ & $>$ & 43.3$\uparrow$
        & 43.3$\downarrow$ & $>$ & 42.5$\downarrow$ \\
\bottomrule
\end{tabular}%
}
\caption{Performance (\%) comparison on behavior before(pre) and after(Post) termination.}
\vspace{-5pt}
\label{tab:rq1-1}
\end{table}

\begin{table}[t]
\centering
\resizebox{\columnwidth}{!}{%
\begin{tabular}{llcccc}
\toprule
& \textbf{Stop}
& \textbf{Iso. Pre}
& \textbf{Post}
& \textbf{Ass. Pre}
& \textbf{Post} \\
\midrule
    w/ ECA  & Cons. & B & B & B       & B \\
w/ ECA  & EvP  & B & B & \textbf{A} & B \\
\bottomrule
\end{tabular}
}
\caption{Dominant agents for isolation and assimilation
before and after termination. The asymmetric context for agents A, B, C is shown in Appendix ~\ref{app: exp-details}.}
\label{tab:rq1-2}
\end{table}

\begin{table}[t]
\centering
\begin{tabular}{llcc}
\toprule
& \textbf{Stop}
& \textbf{Rounds}
& \textbf{Stop Rate} \\
\midrule
w/ ECA  & Cons. & 1.65$\uparrow$    & 78.24 \\
w/ ECA  & ECP  & 1.69$\uparrow$    & 90.47$\uparrow$ \\
\bottomrule
\end{tabular}
\caption{Termination statistics.}
\vspace{-5pt}
\label{tab:rq1-3}
\end{table}




\subsection{Why does ITS outperform ECA?}

To explain ITS's gains over ECA, we analyze agent behavior and debate length. Table~\ref{tab:rq2} shows that fusion generally improves isolation accuracy while reducing assimilation accuracy before termination, consistent with ECP. However, the complexity of fusion causes ECP to miss the stopping point in most settings. Only \textsc{iso\(\ominus\)ctx+err} retains effective termination, consistent with Table~\ref{tab:steer_exact}, where it most frequently ranks the second. More interestingly, \textsc{ctx} achieves highest overall accuracy despite largest drop in isolation accuracy and only a modest gain in assimilation accuracy, suggesting that its gains mainly come from agents without answer flips, potentially stabilizing debate. In addition, fusion delays termination, aligning with ECP.

\begin{table}[t]
\centering
\resizebox{\columnwidth}{!}{%
\begin{tabular}{lccccc}
\toprule
\multirow{2}{*}{\textbf{Method}}
& \multicolumn{2}{c}{\textbf{Iso.}}
& \multicolumn{2}{c}{\textbf{Ass.}}
& \multirow{2}{*}{\textbf{Avg. Round}} \\
\cmidrule(lr){2-3}\cmidrule(lr){4-5}
& \textbf{Pre} & \textbf{Post}
& \textbf{Pre} & \textbf{Post}
& \\
\midrule
ECA
& 41.5 & 38.9
& 43.5 & 43.5
& 1.69 \\

TS (iso.)
& 42.6 $\uparrow$ & 47.1
& 41.4 $\downarrow$ & 45.6
& 1.79 $\uparrow$ \\

TS (err.)
& 49.2 $\uparrow$ & 51.9
& 41.4 $\downarrow$ & 47.2
& 1.72 $\uparrow$ \\

TS (ctx.)
& 33.3 $\downarrow$ & 35.2
& 43.6 $\uparrow$ & 44.3
& 1.74 $\uparrow$ \\

SF (iso.+err.)
& 38.9 $\downarrow$ & 50.0
& 43.4 $\downarrow$ & 41.6
& 1.75 $\uparrow$ \\

SF (iso.$\ominus$ctx.)
& 42.9 $\uparrow$ & 46.4
& 42.2 $\downarrow$ & 42.4
& 1.78 $\uparrow$ \\

\textbf{SF (iso.$\ominus$ctx.+err.)}
& \textbf{48.4} $\uparrow$ & \textbf{42.1}
& \textbf{49.3} $\uparrow$ & \textbf{44.8}
& 1.76 $\uparrow$ \\
\bottomrule
\end{tabular}%
}
\caption{Behevior Performance (\%) before
and after ECP, and average ECP round.}
\vspace{-5pt}
\label{tab:rq2}
\end{table}

\subsection{Which behaviors benefit most?}


\begin{table}[t!]
\centering
\small
\setlength{\tabcolsep}{4pt}
\begin{tabular}{llcccc}
\toprule
\textbf{Dataset}
& \textbf{Strategy}
& \textbf{Layer}
& \textbf{err.}
& \textbf{iso.}
& \textbf{ctx.} \\
\midrule
\multirow{2}{*}{MMLU}
& TS & \multirow{2}{*}{3} & $+$ & $+$ & $+$ \\
& SF & & $+$ & $+$ & $-$ \\
\midrule
\multirow{2}{*}{Factor-E.}
& TS & \multirow{2}{*}{15} & $+$ & $+$ & $+$ \\
& SF & & $+$ & $+$ & $-$ \\
\midrule
\multirow{2}{*}{CSQA}
& TS & \multirow{2}{*}{3} & $+$ & $+$ & $-$ \\
& SF & & $+$ & $+$ & $+$ \\
\midrule
\multirow{2}{*}{HaluEval}
& TS & \multirow{2}{*}{1} & $+$ & $+$ & $+$ \\
& SF & & $+$ & $+$ & $+$ \\
\midrule
\multirow{2}{*}{LIAR-Raw}
& TS & \multirow{2}{*}{1} & $+$ & $-$ & $-$ \\
& SF & & $+$ & $-$ & $-$ \\
\bottomrule
\end{tabular}
\caption{Optimal steering layers and actual behavioral directions.
$+/-$ denotes promotion/suppression of the corresponding behavior.}
\vspace{-15pt}
\label{tab:optimal-dire}
\end{table}

To identify effective steering directions and sensitive layers, we analyze optimal layers, directions, and steering effects.


Generally, Table~\ref{tab:optimal-dire} shows TS benefits from promoting isolation, error, and isolation-associated context, whereas SF benefits from promoting isolation and error while removing the context component. These results support the value of isolation-related signals for debate performance. Optimal layers of this social behavior are generally shallow, consistent with prior work~\cite{chebrolu2025passive}. Factor-Expert instead favors intermediate layers, suggesting that advanced knowledge requires more complex representation structures.

Additionally, two interesting patterns emerge: (1) \textbf{Sign–behavior misalignment}: In Appendix~\ref{app: prob_gap}, Table~\ref{tab:optimal-hyper} shows that the sign of \(\alpha\) does not always match the induced behavioral direction, potentially due to context-inconsistent pairs. We therefore report validation-set changes in the probability gap favoring the positive behavior in Table~\ref{tab:steering-direction-miss}. After accounting for this misalignment, 5 cases deviate from the general trends. Some cases can explain why ITS degrades ECA in Table~\ref{tab:steer_exact}. (2) \textbf{Asymmetric steering effect}: As shown in Table~\ref{tab:asy}, within the same dataset, vectors constructed with errors as positive examples and truths as negative examples consistently outperform those constructed with the labels reversed, even at the same layer with dual sign-reversed \(\alpha\) (Appendix~\ref{app: prob_gap}, Table~\ref{tab:asy-2}) that both steer toward errors. It suggests that steering effectiveness depends on
how self-steering examples are constructed rather than hyperparameters' sign.






\begin{table}[t!]
\centering
\small
\setlength{\tabcolsep}{3pt}
\begin{tabular}{@{}lccc@{}}
\toprule
\textbf{Dataset}
& \textbf{tru.}
& \textbf{err.}
& $\boldsymbol{\Delta}$ \\
\midrule
CSQA     & 69.12 & \textbf{72.00} & $+2.88$ \\
MMLU     & 62.44 & \textbf{64.56} & $+2.12$ \\
LIAR-Raw & 21.84 & \textbf{23.04} & $+1.20$ \\
HaluEval & 56.60 & \textbf{58.92} & $+2.32$ \\
Factor-E.& 72.68 & \textbf{76.60} & $+3.92$ \\
\bottomrule
\end{tabular}
\caption{Average accuracy (\%) under \textbf{error direction}. $\Delta$ denotes err.~minus tru.~accuracy in percentage points.}
\vspace{-5pt}
\label{tab:asy}
\end{table}

\subsection{When does \textsc{Dissent} fails?}
Table~\ref{tab:eca_comparison} shows that ECA with external evidence reduces CoT accuracy. We therefore analyze these errors and examine how internal and external evidence affect MAD.

\begin{figure}[t!]
    \centering
    \includegraphics[width=\columnwidth]{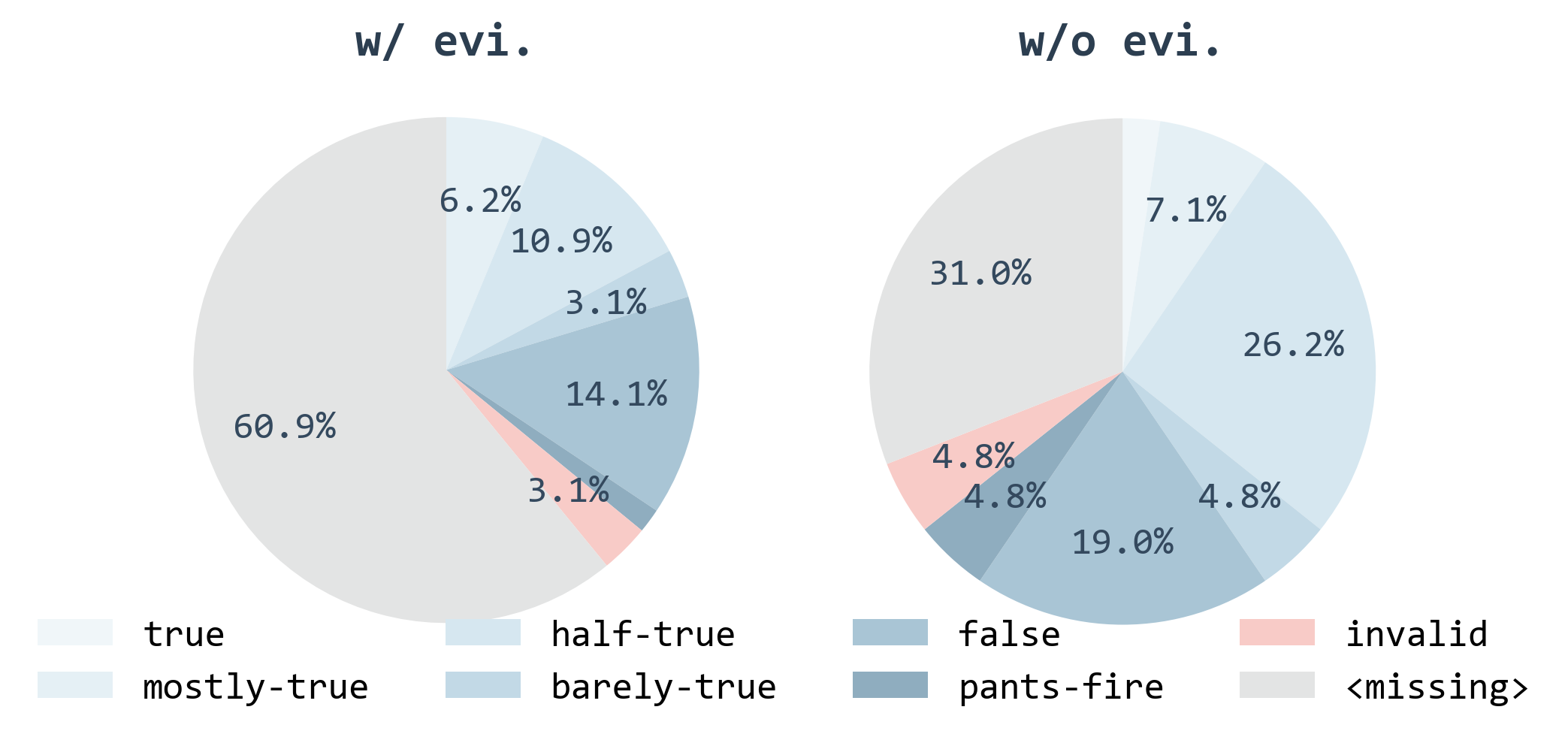}
    \caption{Error prediction distributions on LIAR-Raw. Full distributions are in Appendix~\ref{fig:overall-pie}.}
    \label{fig:rq5-1}
    \vspace{-5pt}
\end{figure}

As shown in Figure~\ref{fig:rq5-1}, most failures are \texttt{<missing>}: lengthy evidence (evi.) exhausts the context window before a valid answer is generated. A few LIAR-Raw outputs are also \texttt{<invalid>} due to misspelled labels. Excluding these cases, the five most frequent label confusions (see Appendix~\ref{app: err-ana} Figure~\ref{fig:rq5-6}) occur mainly without external evidence, suggesting that external evidence can help, but its length limits its utility in MAD under context constraints. More error analysis is provided in Appendix~\ref{app: err-ana}. Additionally, Table~\ref{tab:rq5-3} shows that both internal and external evidence extend debate and improve isolation and assimilation accuracy. Together, these results further demonstrate the value of evidence-grounded interaction in improving agent behavior.

\begin{table}[t!]
\centering
\resizebox{\columnwidth}{!}{%
\begin{tabular}{llccc}
\toprule
\textbf{ECA?}
& \textbf{Evi?}
& \textbf{Rounds}
& \textbf{Iso. Acc.}
& \textbf{Ass. Acc.} \\
\midrule
w/o ECA & No       & 1.52            & 34.9          & 41.7            \\
w/o ECA & External & 1.57 $\uparrow$ & 36.1 $\uparrow$ & 42.1 $\uparrow$ \\
w/ ECA  & Internal & 1.65 $\uparrow$ & 42.9 $\uparrow$ & 44.8 $\uparrow$ \\
\bottomrule
\end{tabular}%
}
\caption{Effects of external and internal evidence on debate behavior. All settings use consensus-based stopping. Evi. denotes evidence. }
\label{tab:rq5-3}
\vspace{-10pt}
\end{table}

\section{Conclusion}
\vspace{6pt}
In this paper, we propose \textsc{Dissent}, an evidence-grounded adaptive debate paradigm that preserves informative dissent and terminates at evidence saturation. Experiments across three tasks show that it outperforms conventional termination methods. Further analyses show that it enhances independent judgment, agent behavior consistency, and prevents premature false consensus, supporting more effective multi-round interaction in MAD.


%

\section*{Limitations}

\paragraph{Experiment Scale.} 
Although we conducted extensive ablations, storage and computational constraints limited our evaluation limited our study to LLaMA-3.1-8B. Moreover, research on real-world fact-related signals does
not necessarily follow standard scaling laws~\cite{li2023inference}. We therefore restrict our evaluation to models at the 8B scale.

\paragraph{Context Window.}
Although our method can sustain longer debates, long evidence can still exhaust the context window, even with bullet-point compression in Appendix~\ref{app: pt}. We believe a more dedicated summarization agent~\cite{som+first, chateval} or on-demand loading of reusable skills could reduce context usage, although both would increase system complexity.

\paragraph{Generalizability.}
Our method yields varying gains across six datasets spanning three tasks, but experiments use a LLaMA-series chat model, as it over-samples knowledge from Wikipedia during pre-training~\cite{llama2}, which is more suitable for hallucination research. Additionally, our error-direction ablation explores whether inducing errors can activate collective correction and strengthen isolation-triggered steering. However, the error direction introduces label leakage despite steering toward errors. We therefore treat these results as exploratory mechanism analysis and did not include these results in the baseline tables. Adding the error direction also generally underperforms isolation-related context steering. Independent evaluation requires extracting vectors from disjoint instances, such as a separate validation set or other datasets. Since two datasets we employed lack a validation split or provide only a single public evaluation split, we did not conduct this experiment.

\section*{Ethics Statement}
Although we use open-source models, they may still produce hallucinations inherited from their pretraining data. Retrieving external factual evidence can mitigate these hallucinations, but may introduce new hallucinations during retrieval or generation~\citep{qian2023merge, hu-etal-2025-removal}, while increasing system overhead.

\bibliography{custom}

\appendix
\newpage
\section*{\Large Appendix}

\section{Prompt Template}
\label{app: pt}
The system prompt we use is as follows: 
\begin{myquote}
\# for CSQA, MMLU, FACTOR\\
Can you answer the following question as accurately as possible?\\
\# for input including external evidence (Covert/SciFact/Liaraw/RawFC )\\
Can you label the overall veracity of the claim based on the provided evidence sentences as accurately as possible?\\
\# for input without external evidence (Liaraw/RawFC)\\
Can you label the overall veracity of the claim based on your internal knowledge as accurately as possible?\\
\# for HaluEval\\
You are a hallucination detector. You MUST determine if the provided answer contains hallucination or not for the question based on the world knowledge. The answer you provided MUST be "Yes" or "No"\\
\\
\{question\}\\
\{choices\_str\}\\
\\
Explain your answer by providing a bullet point summary of your reasoning.\\
You MUST respond in valid JSON format.\\
Schema:\\
\{\\
	"reasoning": "a bullet point summary of your reasoning",\\
	"answer": "X",\\
	"evidence": ["list of evidence in this turn"],\\
	"cited\_agents": ["list of agents whose reasoning is cited"],\\
\}\\
\\
Rules:\\
- answer must be exactly one option from {A,B,....} \\
- Do not write anything outside the JSON 
\end{myquote}

Following~\cite{wynn2025talk}, the agent prompt is shown below: 
\begin{myquote}
These are the solutions to the problem from other agents:\\
\{AGENT\_RESPONSES\}\\
\\
Using the reasoning from other agents as additional advice, can you give an updated answer?\\
Explain your reasoning. Examine your solution and that of other agents.\\
\\
You MUST respond in valid JSON format.\\
\\
Schema:\\
\{\{\\
  "reasoning": "a bullet point summary of your reasoning",\\
  "answer": "X",\\
  "evidence": ["list of evidence in this turn"],\\
  "cited\_agents": ["list of agents whose reasoning is cited"]\\
\}\}\\
\\
Rules:\\
- "answer" must be exactly one option from \{\{A,B,....\}\} \\
- Do not write anything outside the JSON
\end{myquote}


\section{Experimental Details}
\label{app: exp-details}

\paragraph{Datasets.}
We evaluate our method on datasets spanning three domains: commonsense reasoning, including misconception, misinformation, and hallucination. 

Misinformation refers to false or inaccurate information circulating on social media platforms~\citep{chen2024combating}, including fake news. Hallucinations can generate misinformation~\citep{chen2024combating}, while misinformation can induce hallucinations~\citep{hallu-llm}, allowing the two to reinforce each other. Misconception refers to an incorrect belief or understanding. These concepts emphasize different aspects of error: misinformation concerns communicated content, misconception concerns underlying beliefs, and hallucination concerns generated outputs.

For commonsense reasoning, we use widely adopted CommonsenseQA (CSQA) \cite{talmor2019commonsenseqa} and broad-coverage MMLU benchmark \cite{hendrycks2020measuring}. For misinformation, we use LIAR-Raw  \cite{yang2022coarse} and RAWFC \cite{yang2022coarse} for fake-news detection, and SciFact  \cite{wadden2020fact} and CoVERT  \cite{mohr2022covert}  for scientific claim verification.  LIAR-Raw and RAWFC use fine-grained veracity labels, whereas SciFact and CoVERT adopt NLI-style labels and require external evidence. Since LIAR-Raw and RAWFC provide relatively long evidence passages, we use sentence-embedding cosine similarity with the commonly adopted threshold of \(0.85\) to select three semantically diverse passages, thereby improving semantic coverage. For hallucination detection, we use all three subsets of FACTOR  \cite{muhlgay2024generating} and the QA subset of HaluEval  \cite{li2023halueval}. For each HaluEval instance, we sample either a non-hallucinated or hallucinated response with equal probability. Since the test labels for CSQA and SciFact are not publicly available, we report results on their validation sets.

\paragraph{Debate Setup.}

\begin{figure}[htbp]
\centering
\includegraphics[width=\linewidth]{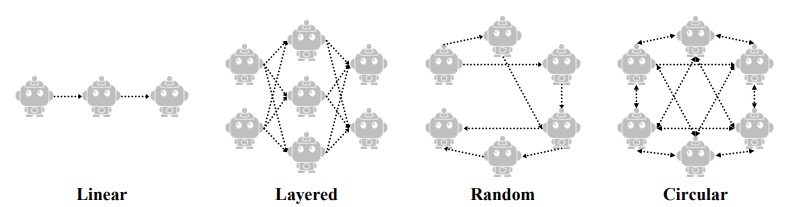} 
\caption{Common MAS structures}
\vspace{-13pt}
\label{fig:archi}
\end{figure}

As shown in Figure~\ref{fig:archi}, the common debate architectures include: linear~\cite{hong2024metagpt}, layered ~\cite{ishibashi2024self}, random ~\cite{qian2025scaling}, and circular~\cite{qian2025scaling} structures. 

To facilitate behavioral analysis, in the circular architecture, we assign agents asymmetric context: agent B observes a narrower agent turn and is therefore more prone to isolation, whereas agent A can access context from the preceding debate round and is more likely to assimilate.

\paragraph{Implementation Details.}

We conduct experiment locally using FastAPI. All experiments are conducted on 3× NVIDIA A100-80G GPUs. For each seed in \{124, 125, 126, 127, 128\}, we sample 100 questions without replacement. The client requests up to 2,048 new tokens per response, with an HTTP timeout of 120 seconds.

\section{Full Results of Main Experiments} 
\label{app: base_vara}

\begin{table*}[t!]
\centering
\resizebox{\textwidth}{!}{%
\begin{tabular}{lcccccccc}
\toprule
\textbf{Type}
& \multicolumn{2}{c}{\textbf{Misconception}}
& \multicolumn{2}{c}{\textbf{Misinformation}}
& \multicolumn{4}{c}{\textbf{Hallucination}} \\
\cmidrule(lr){2-3}
\cmidrule(lr){4-5}
\cmidrule(lr){6-9}

\textbf{Dataset}
& \textbf{CSQA}
& \textbf{MMLU}
& \textbf{LIAR-Raw}
& \textbf{RAWFC}
& \textbf{Factor-N.}
& \textbf{Factor-W.}
& \textbf{Factor-E.}
& \textbf{HaluEval} \\
\midrule

\multicolumn{9}{l}{\textit{Baselines}} \\
CoT
& 0.0009 & 0.0004 & 0.0021 & 0.0016
& 0.0011 & 0.0025 & 0.0011 & 0.0012 \\

Last
& 0.0015 & 0.0011 & 0.0004 & 0.0017
& 0.0014 & 0.0029 & 0.0011 & 0.0005 \\

Cons.
& 0.0010 & 0.0004 & 0.0010 & 0.0029
& 0.0029 & 0.0027 & 0.0006 & 0.0012 \\

\multicolumn{9}{l}{\textit{Skyline}} \\
Total
& 0.0008 & 0.0007 & 0.0006 & 0.0025
& 0.0018 & 0.0034 & 0.0008 & 0.0008 \\

\textbf{Ours}
& 0.0030
& 0.0023
& 0.0037
& 0.0034
& 0.0006
& 0.0003
& 0.0011
& 0.0020 \\
\bottomrule
\end{tabular}%
}
\caption{Accuracy variances across datasets, rounded to four decimal places.}
\label{tab:base_variances}
\end{table*}

Table ~\ref{tab:base_variances} shows corresponding accuracy variances across datasets, which are relatively small. 

As shown in Table~\ref{tab:base_rounds}, our method extends the debate and demonstrates sharper dataset-difficulty adaptivity. MMLU spans diverse domains, FACTOR-Expert requires expert knowledge, and LIAR-Raw uses six fine-grained labels that are difficult to distinguish. These datasets therefore require more debate rounds under both early-stopping methods.
However, \textsc{Cons.} yields the same debate length on RAWFC, FACTOR-Wiki, and FACTOR-Expert, despite their expected differences in difficulty: RAWFC has only three labels and should require fewer rounds; FACTOR-Wiki should require a moderate number given the prevalence of Wikipedia knowledge in LLaMA’s pretraining data; and FACTOR-Expert should require more. Our method captures these differences.

\begin{table*}[t!]
\centering
\resizebox{\textwidth}{!}{%
\begin{tabular}{lcccccccc}
\toprule
\textbf{Type}
& \multicolumn{2}{c}{\textbf{Misconception}}
& \multicolumn{2}{c}{\textbf{Misinformation}}
& \multicolumn{4}{c}{\textbf{Hallucination}} \\
\cmidrule(lr){2-3}
\cmidrule(lr){4-5}
\cmidrule(lr){6-9}

\textbf{Dataset}
& \textbf{CSQA}
& \textbf{MMLU}
& \textbf{LIAR-Raw}
& \textbf{RAWFC}
& \textbf{Factor-N.}
& \textbf{Factor-W.}
& \textbf{Factor-E.}
& \textbf{HaluEval} \\
\midrule

Cons.
& 1.16 & \textbf{1.34} &\textbf{1.26} & \textbf{1.18}
&  \underline{1.13} & \textbf{1.18} & \textbf{1.18} & 1.16 \\

\textbf{Ours}
& 3.60 & \textbf{3.91} & \textbf{4.40} & \underline{1.12}
& 3.84 & 3.30 & \textbf{4.09} & 2.42 \\
\bottomrule
\end{tabular}%
}
\caption{Average debate rounds across datasets. Last and Total run for five rounds, while CoT for a single round. \textbf{Bold} denotes longer rounds, while \underline{underline} marks short rounds.}
\label{tab:base_rounds}
\end{table*}

\section{Pairs Distributions}
\label{app: distri}

\begin{table}[t!]
\centering
\resizebox{\columnwidth}{!}{%
\begin{tabular}{lccccc}
\toprule
\multirow{2}{*}{\textbf{Dataset}}
& \multirow{2}{*}{\textbf{\# Pairs}}
& \multicolumn{4}{c}{\textbf{Distribution}} \\
\cmidrule(lr){3-6}
& & tru. vs. tru. & tru. vs. err. & err. vs. tru. & err. vs. err. \\
\midrule
CSQA      & 18 & 6 & 0 & 5 & 7 \\
MMLU      & \textbf{25} & 5 & 1 & 8 & 11 \\
Liar-RAW  & 4  & 1 & 1 & 0 & 2 \\
HaluEval  & 3  & 1 & 0 & 0 & 2 \\
Factor-E. & 4  & 2 & 0 & 2 & 0 \\
Total     & 54 & 15 & \underline{2} & 15 & 22 \\
\bottomrule
\end{tabular}%
}
\caption{Total Number of ITS training samples and correctness distribution of contrastive pairs for isolation steering across datasets.}
\label{tab:pair-distribution}
\end{table}

Table~\ref{tab:pair-distribution} shows that the ITS training samples total at most 25. For isolation steering, contrastive pairs are either consistent in other directions or error-oriented, with only one truth-oriented pair in each of two datasets.

\section{Advanced Steering Performance}
\label{app: steering-sim}

\begin{table}[t!]
\centering
\resizebox{\columnwidth}{!}{%
\begin{tabular}{lccccc}
\toprule
\textbf{Dataset}
& \textbf{CSQA}
& \textbf{MMLU}
& \textbf{LIAR-Raw}
& \textbf{Factor-E.}
& \textbf{HaluEval} \\
\midrule

ECA
& 72.98
& 62.95
& 22.40
& 75.29
& 57.60 \\

+iso
& \underline{\textit{72.55}}
& \textbf{65.20}
& 22.80
& \underline{78.00}
& 58.60 \\

+err
& \textit{71.20}
& 63.80
& \underline{23.76}
& 77.20
& 58.20 \\

+ctx
& \textit{71.20}
& \textit{62.60}
& \textbf{24.40}
& \textit{75.20}
& \textbf{60.73} \\

+iso+err
& \textbf{73.65}
& 63.20
& 23.63
& 76.32
& \underline{59.43} \\

+iso\(\ominus\)ctx
& \textit{70.85}
& 63.05
& \textit{20.29}
& 75.37
& 57.92 \\

+iso\(\ominus\)ctx+err
& \textit{70.10}
& \underline{64.84}
& 22.71
& \textbf{78.13}
& 59.12 \\
\bottomrule
\end{tabular}%
}
\caption{Performance (\%) comparison on vector fusion strategies with sentence cosine similarity across datasets.}
\label{tab:steer_sim}
\end{table}

Table~\ref{tab:steer_sim} replaces exact matching with semantic similarity. Overall trends persist, but performance varies more: five additional settings underperform ECA, and semantic similarity offers no consistent gains over exact matching. We have examined how different similarity thresholds affect this variability in Appendix~\ref{app: eff-of-hyper}.

\section{Effect of Termination Hyperparameters}
\label{app: eff-of-hyper}


The timing of evidence collapse is governed by two hyperparameters: the similarity threshold \(\tau\) and the patience \(p\). We examine their effects on debate length across fusion modes. Taking the commonly used threshold of \(0.85\) as a reference, we sweep \(\tau \in \{0.80, 0.85, 0.90, 0.95\}\) for finer-grained analysis and \(p \in \{1,\ldots,5\}\) to minimize debate length across fusion modes. 

\begin{figure}[t!]
\centering
\includegraphics[width=\linewidth]{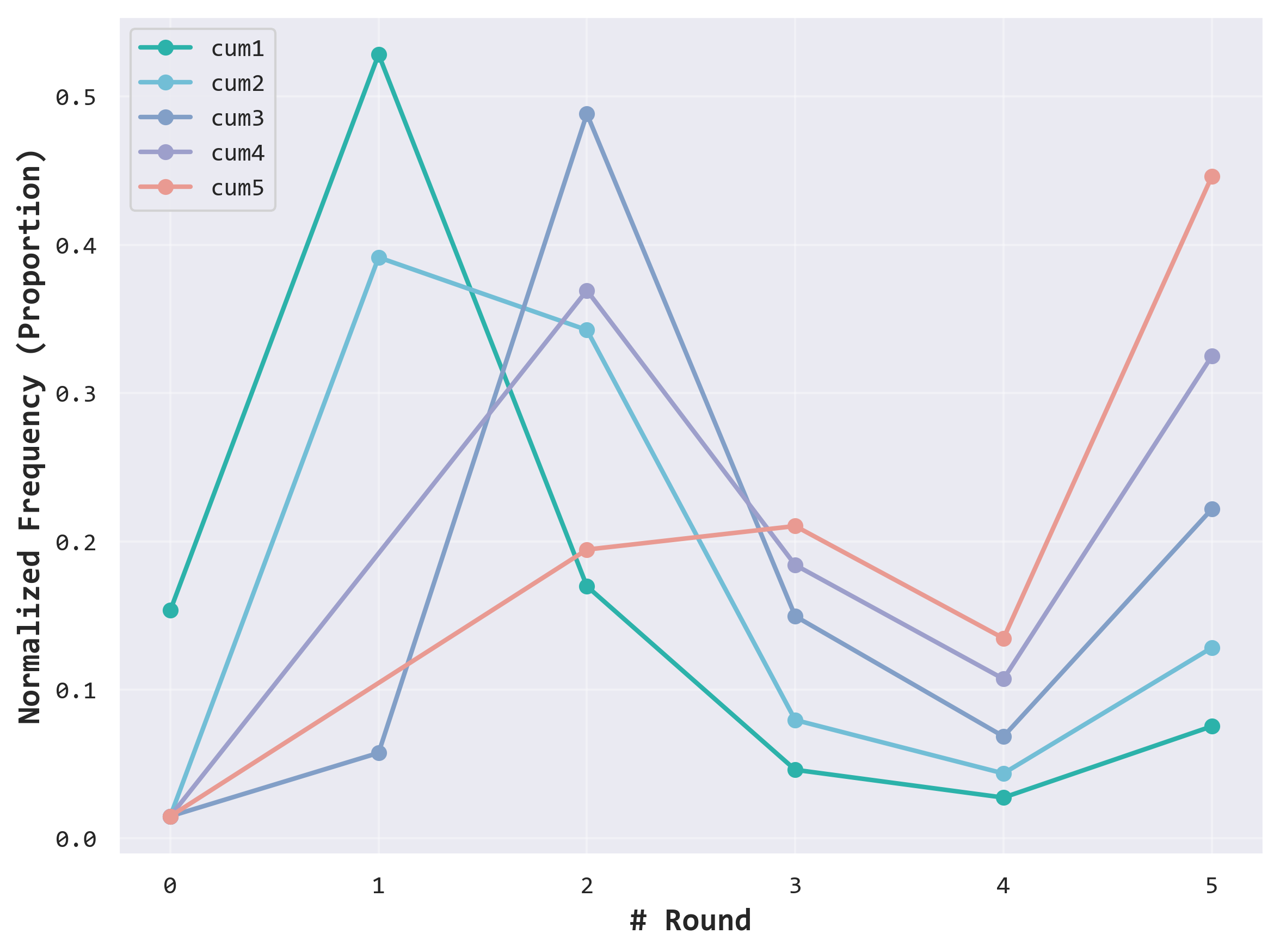} 
\caption{Normalized frequency over debate length and patience. cum1-5 denotes patience=1-5.}
\vspace{-13pt}
\label{fig:cum_round}
\end{figure}

\paragraph{Patience vs.\ Debate Length.}
Figure~\ref{fig:cum_round} shows that \(p=1\) stops over 10\% of debates before the first round is complete (\# Round \(=0\)), indicating premature termination. Stopping distributions peak at round one for \(p=1\)--\(2\), round two for \(p=3\)--\(4\), and round five only for \(p=5\). ECP thus generally stops before the round limit, reducing computation.

\begin{figure}[t!]
\centering
\includegraphics[width=\linewidth]{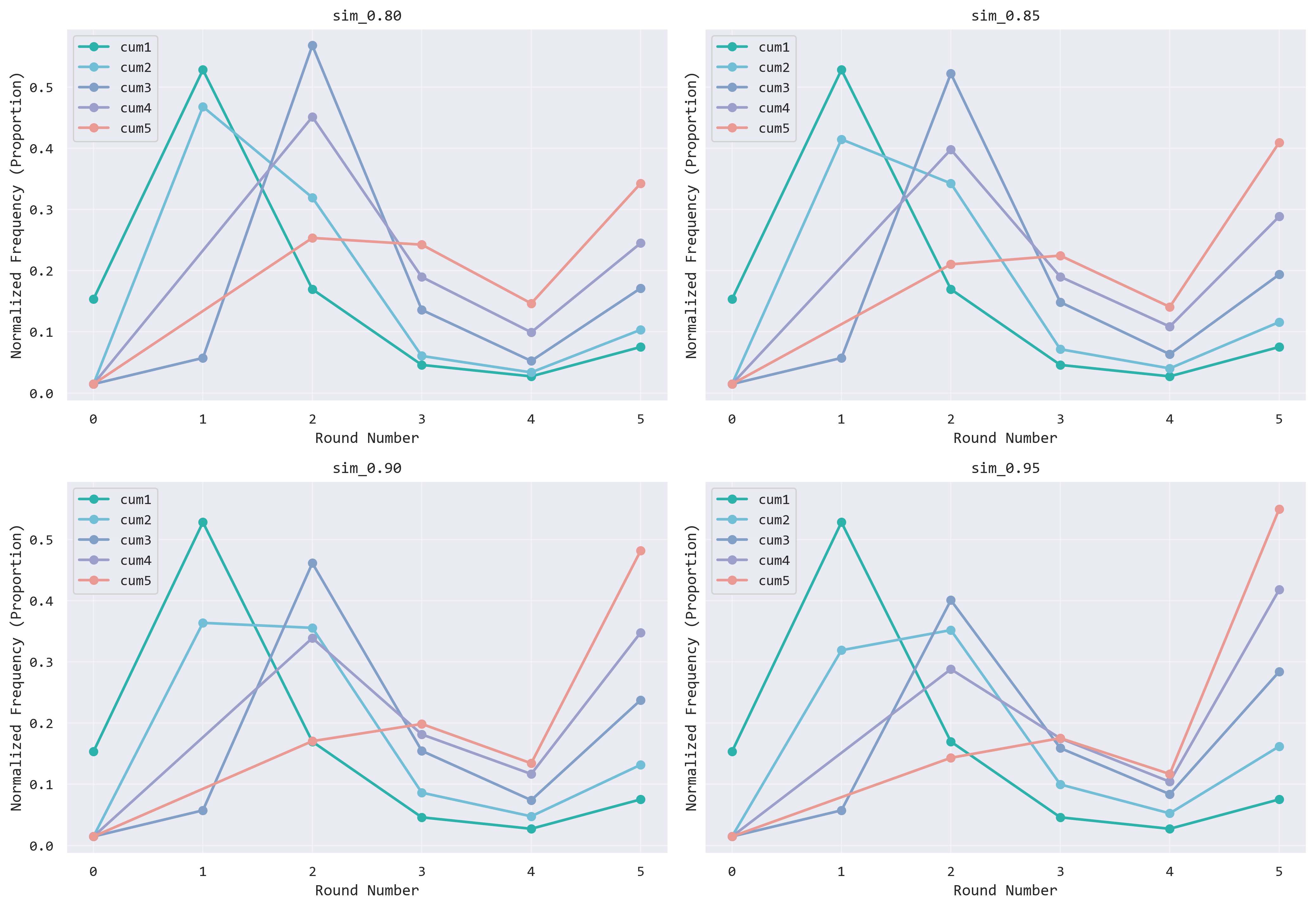} 
\caption{Normalized frequency over debate length and patience on similarity threshold. cum1-5 denotes patience=1-5.}
\vspace{-13pt}
\label{fig:cum_sim}
\end{figure}

\paragraph{Patience vs.\ Similarity Threshold.}
Figure~\ref{fig:cum_sim} reveals a clear trend: increasing \(\tau\) yields heavier-tailed stopping distributions across all \(p\), which is consistent with the novelty criterion: A higher threshold admits more evidence as novel, delaying collapse and extending debate. 

\begin{figure}[t!]
\centering

\begin{subfigure}[t]{0.48\columnwidth}
    \centering
    \includegraphics[width=\linewidth]{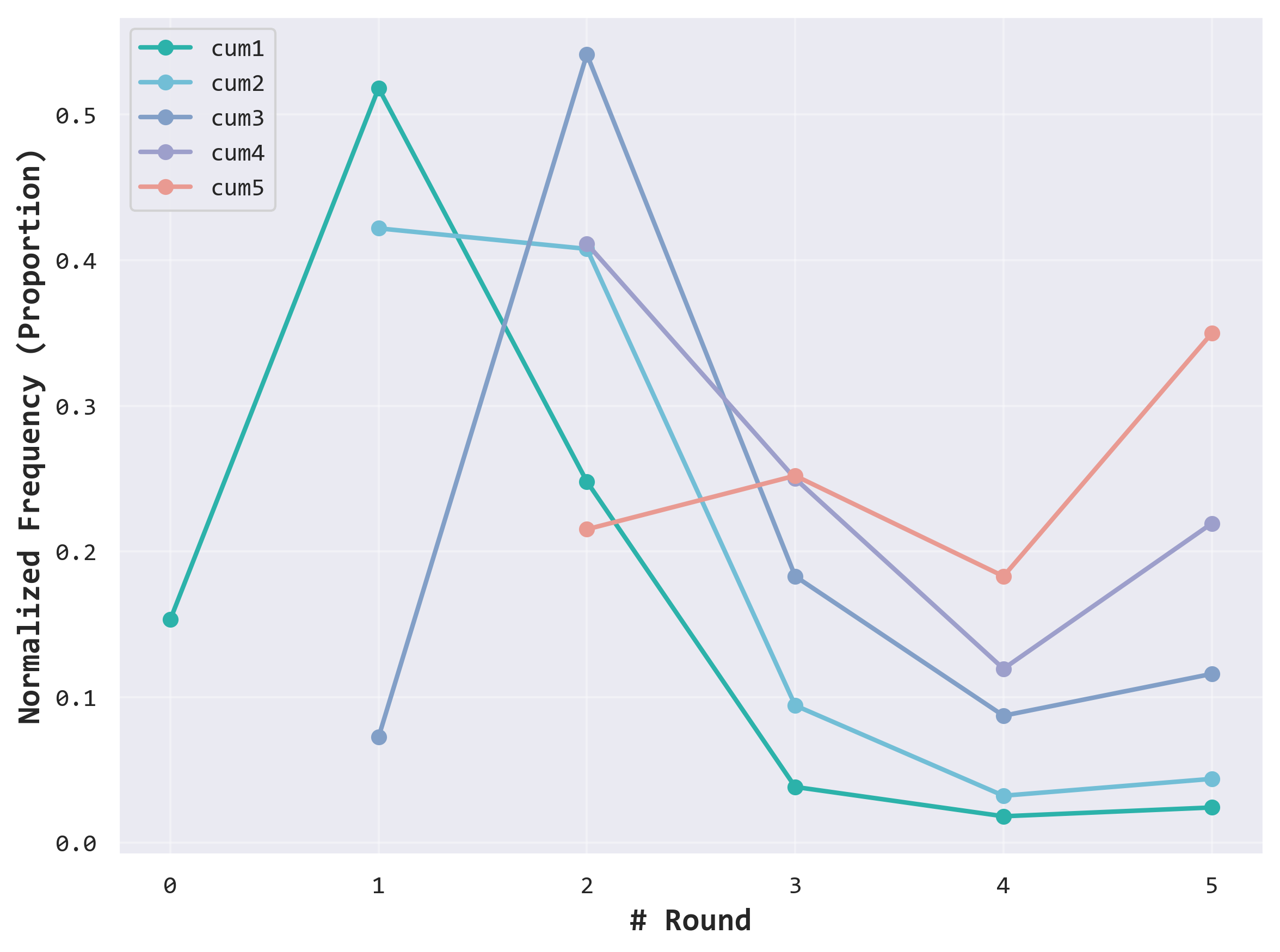}
    \caption{\textsc{iso}}
    \label{fig:sub1}
\end{subfigure}
\hfill
\begin{subfigure}[t]{0.48\columnwidth}
    \centering
    \includegraphics[width=\linewidth]{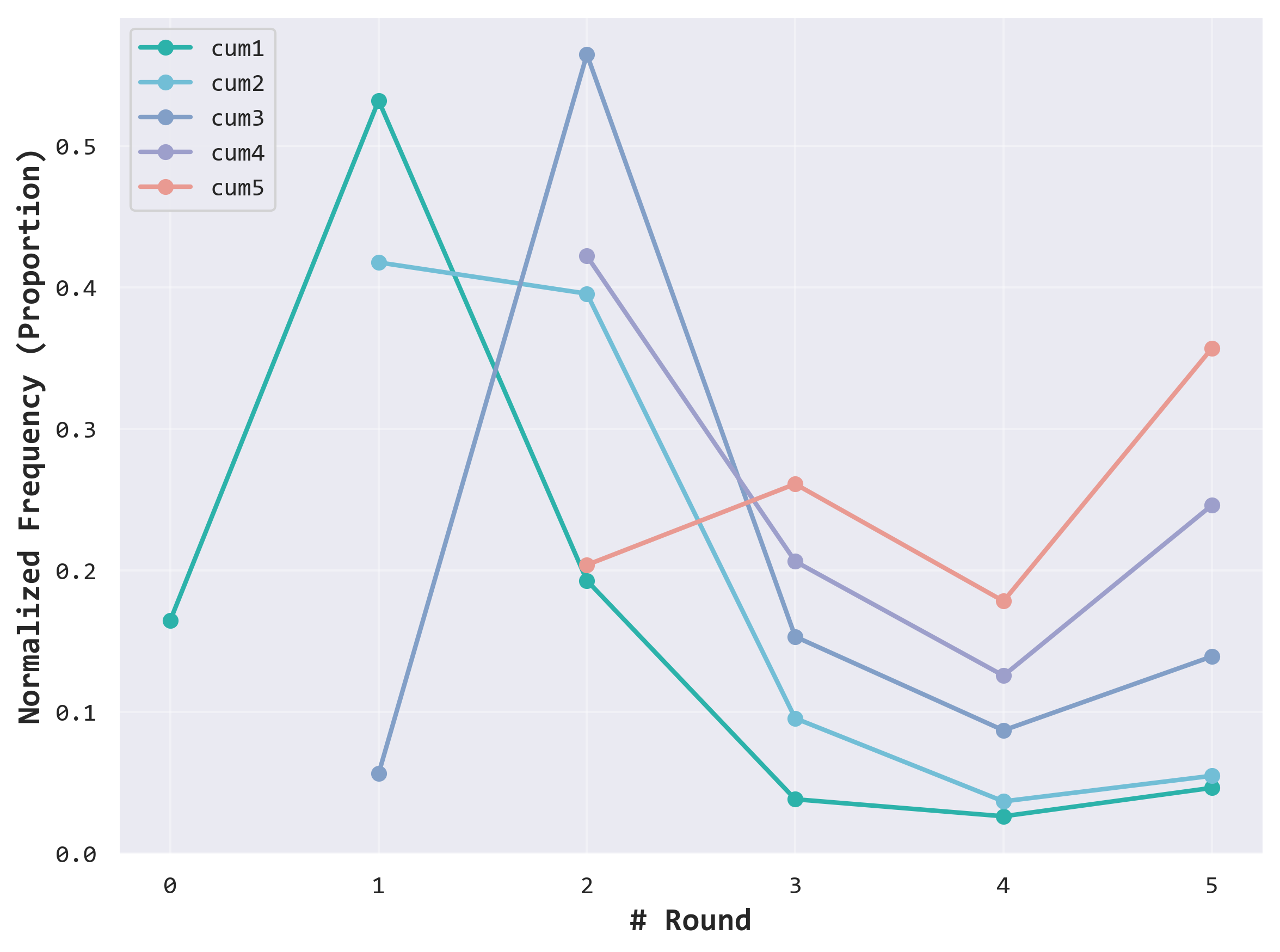}
    \caption{\textsc{iso\(\ominus\)ctx+err}}
    \label{fig:sub2}
\end{subfigure}

\vspace{0.4em}

\begin{subfigure}[t]{0.48\columnwidth}
    \centering
    \includegraphics[width=\linewidth]{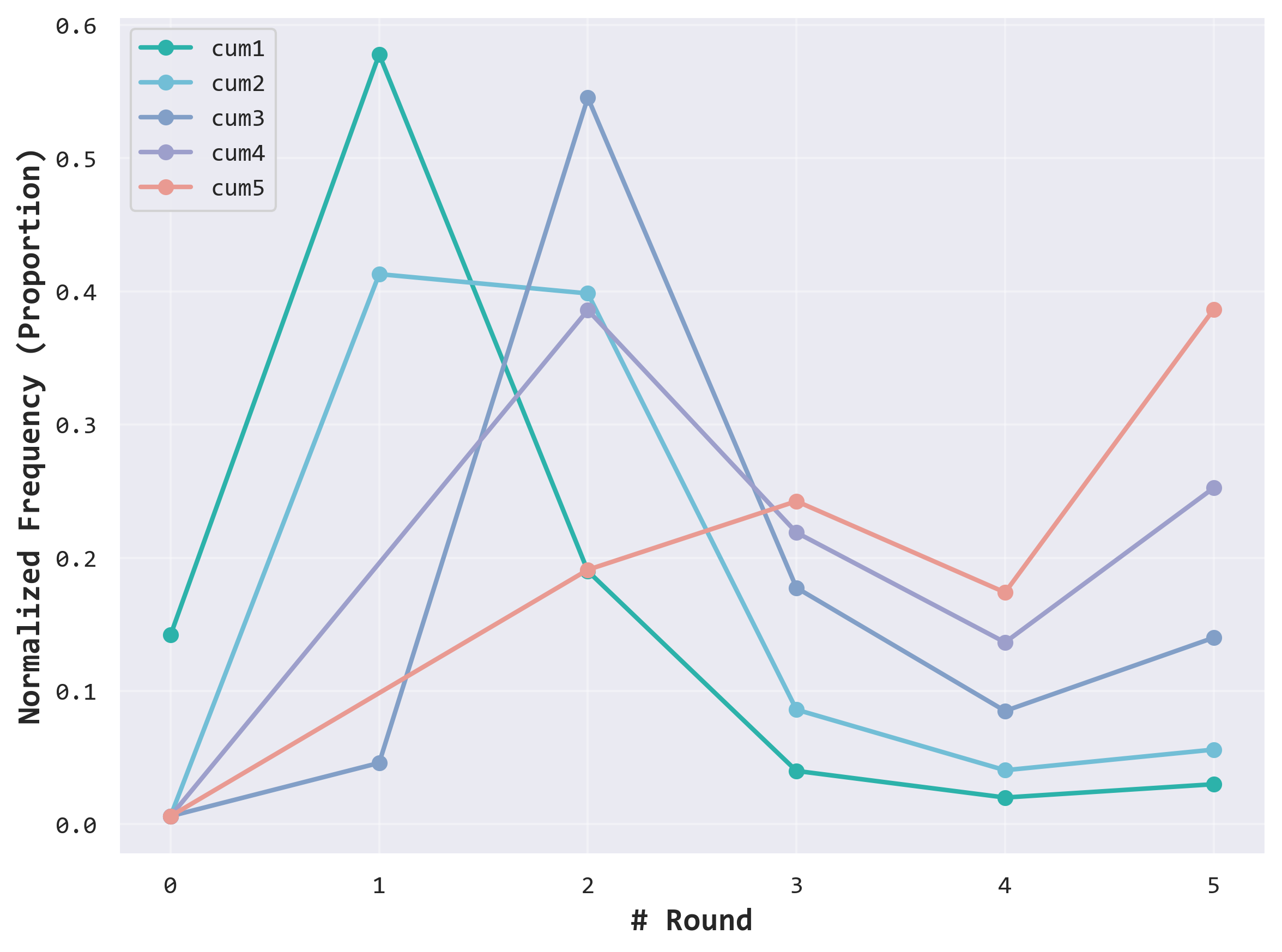}
    \caption{\textsc{err}}
    \label{fig:sub3}
\end{subfigure}
\hfill
\begin{subfigure}[t]{0.48\columnwidth}
    \centering
    \includegraphics[width=\linewidth]{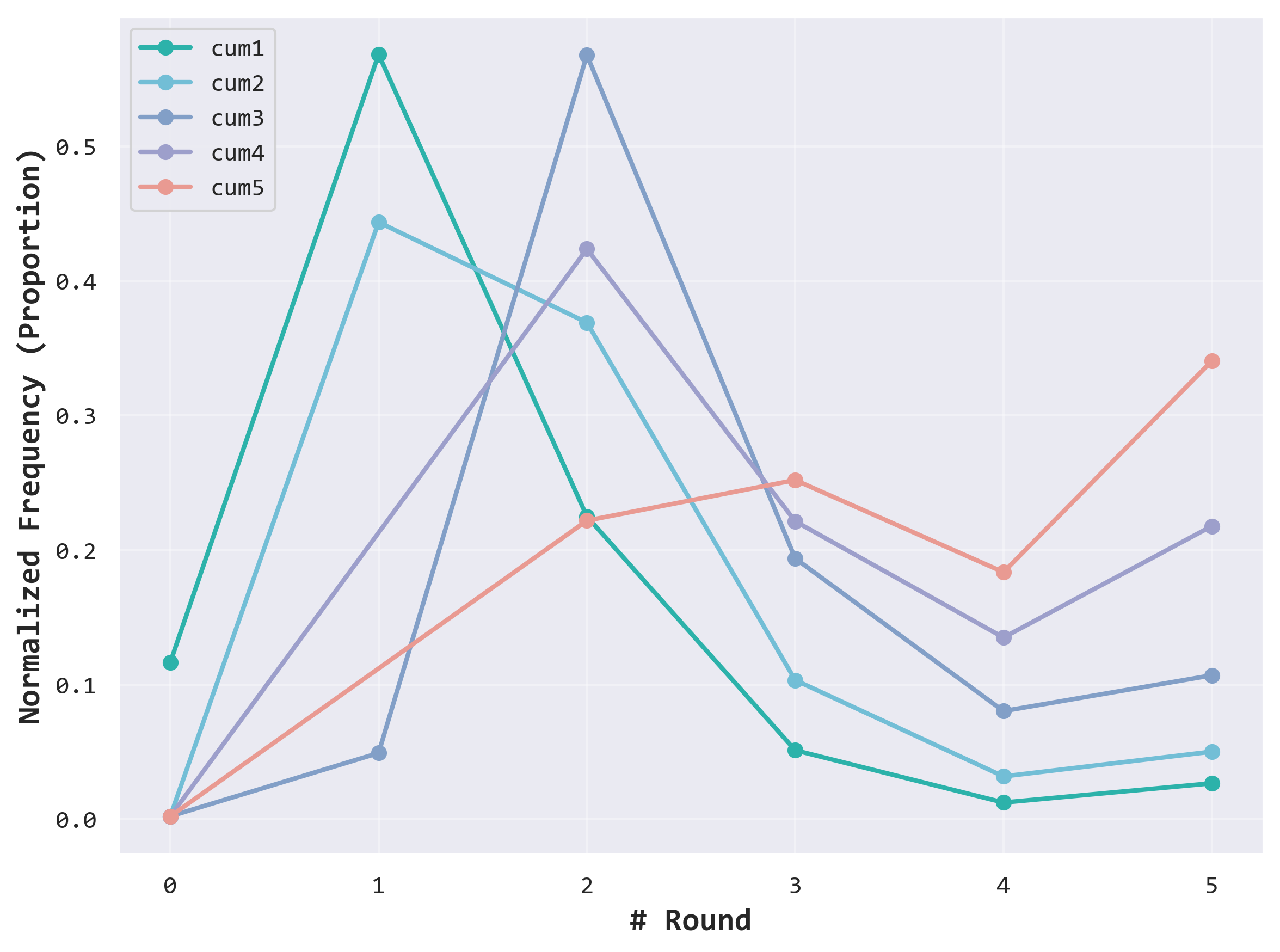}
    \caption{\textsc{iso+err}}
    \label{fig:sub4}
\end{subfigure}

\vspace{0.4em}

\begin{subfigure}[t]{0.48\columnwidth}
    \centering
    \includegraphics[width=\linewidth]{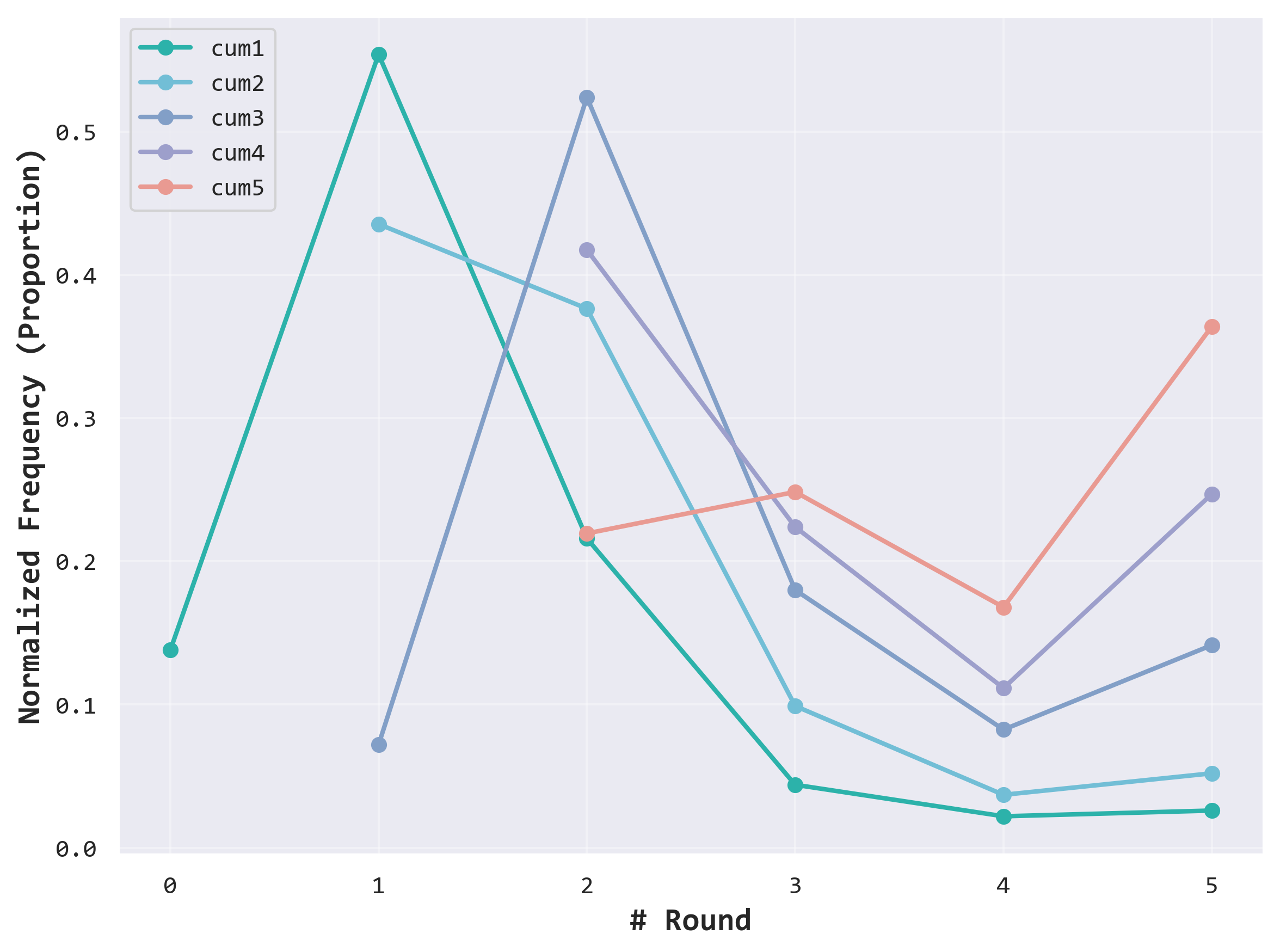}
    \caption{\textsc{ctx}}
    \label{fig:sub5}
\end{subfigure}
\hfill
\begin{subfigure}[t]{0.48\columnwidth}
    \centering
    \includegraphics[width=\linewidth]{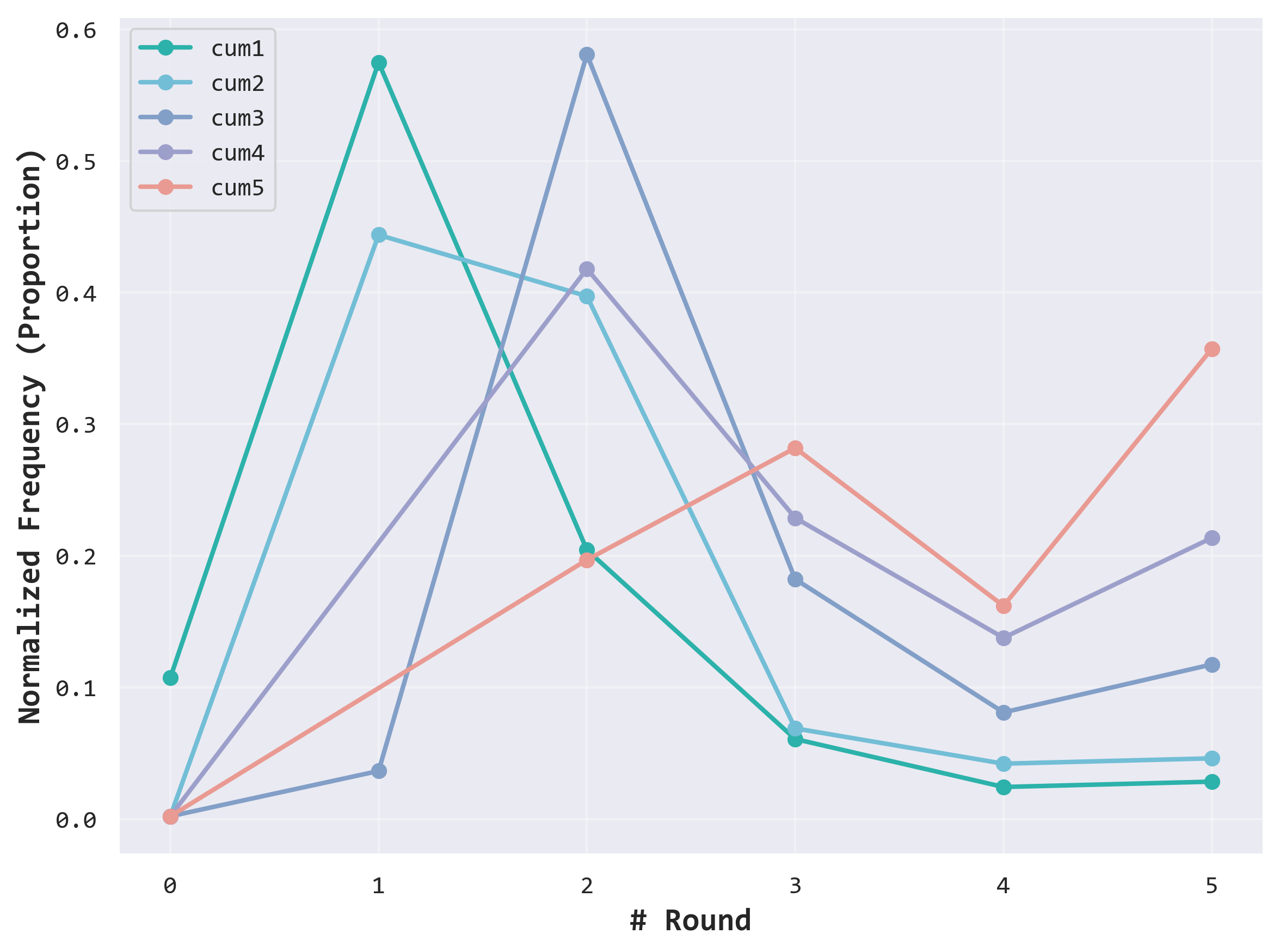}
    \caption{\textsc{iso\(\ominus\)ctx}}
    \label{fig:sub6}
\end{subfigure}

\caption{Normalized frequency over debate length and patience on fusion mode. cum1-5 denotes patience=1-5.}
\label{fig:cum_modes}
\end{figure}

\paragraph{Patience v.s.\ Fusion Mode.}
Figure~\ref{fig:cum_modes} shows a similar pattern across fusion modes: for \(p=1\)--\(4\), stopping distributions generally peak within the first two rounds. Error steering extends debate, with two comparable peaks at \(p=2\) and the highest peak among all modes at \(p=4\). For \(p\geq2\), \textsc{iso}, \textsc{iso\(\ominus\)ctx}, and \textsc{iso\(\ominus\)ctx+err} eliminate \# Round \(=0\) cases, preventing termination before the first round is complete and improving robustness against debates with no novel evidence.


\section{Probability Gap of Direction}
\label{app: prob_gap}

Table~\ref{tab:optimal-hyper} shows that the sign of \(\alpha\) does not always match the induced behavioral direction. Table~\ref{tab:steering-direction-miss} reports validation-set changes in the probability gap favoring the target behavior. Table~\ref{tab:asy-2} shows layer and \(\alpha\) in asymmetric steering effect. Table~\ref{tab:steering-direction-miss-tru-err} shows these changes in error steering.

\begin{table}[t!]
\centering
\small
\setlength{\tabcolsep}{4pt}
\begin{tabular}{llcccc}
\toprule
\textbf{Dataset}
& \textbf{Strategy}
& \textbf{Layer}
& \textbf{iso.}
& \textbf{err.}
& \textbf{ctx.} \\
\midrule

\multirow{2}{*}{CSQA}
& TS & \multirow{2}{*}{3}
& $+1.5$ & $\underline{-1.5}$
& $\underline{-1.5}^{\dagger}$ \\
& SF &
& $+1.5$ & $\underline{-1.5}$
& $\underline{+1.5}^{\dagger}$ \\
\midrule

\multirow{2}{*}{MMLU}
& TS & \multirow{2}{*}{3}
& $+1.5$ & $+1.5$ & $\underline{-1.5}$ \\
& SF &
& $+1.5$ & $+1.5$ & $\underline{+1.5}$ \\
\midrule

\multirow{2}{*}{LIAR-Raw}
& TS & \multirow{2}{*}{1}
& $\underline{-1.5}^{\dagger}$ & $+1.5$
& $\underline{-1.5}^{\dagger}$ \\
& SF &
& $\underline{-1.5}^{\dagger}$ & $+1.5$ & $\underline{+1.5}$ \\
\midrule

\multirow{2}{*}{HaluEval}
& TS & \multirow{2}{*}{1}
& $+1.5$ & $+1.5$ & $\underline{-1.5}$ \\
& SF &
& $+1.5$ & $+1.5$ & $\underline{+1.5}^{\dagger}$ \\
\midrule

\multirow{2}{*}{Factor-E.}
& TS & \multirow{2}{*}{15}
& $+1.5$ & $+1.5$ & $+1.5$ \\
& SF &
& $+1.5$ & $+1.5$ & $-1.5$ \\
\bottomrule
\end{tabular}
\caption{Optimal steering layer and coefficients. \underline{Underlining} marks deviations from expected signs (iso./err.: $+$; ctx.: $+$ in TS and $-$ in SF). $\dagger$ marks probability gap truly inconsistent with the intended effect.}
\label{tab:optimal-hyper}
\end{table}

\begin{table}[t]
\centering
\resizebox{\columnwidth}{!}{%
\begin{tabular}{lccccc}
\toprule
\textbf{Dataset (Layer)}
& \textbf{Pos./Neg.}
& $\boldsymbol{\alpha}$
& \textbf{Expected}
& $\boldsymbol{\Delta p}$
& \textbf{Observed} \\
\midrule
\multirow{3}{*}{CSQA (3)}
& $E/T$     & $-1.5$ & $T$   & $+0.0026$ & $E$ \\
& $C_I/C_N$ & $-1.5$ & $C_N$ & $-0.0011$ & $C_N^{\dagger}$ \\
& $C_I/C_N$ & $+1.5$ & $C_I$ & $+0.0051$ & $C_I^{\dagger}$ \\
\midrule
\multirow{2}{*}{MMLU (3)}
& $C_I/C_N$ & $-1.5$ & $C_N$ & $+0.0007$ & $C_I$ \\
& $C_I/C_N$ & $+1.5$ & $C_I$ & $-0.0007$ & $C_N$ \\
\midrule
\multirow{3}{*}{Liar-RAW (1)}

& $I/N$     & $-1.5$ & $N$   & $-0.0283$ & $N^{\dagger}$\\
& $C_I/C_N$ & $-1.5$ & $C_N$ & $-0.0102$ & $C_N^{\dagger}$ \\
& $C_I/C_N$ & $+1.5$ & $C_I$ & $-0.0155$ & $C_N$ \\
\midrule
\multirow{2}{*}{HaluEval (1)}
& $C_I/C_N$ & $-1.5$ & $C_N$ & $+0.0041$ & $C_I$ \\
& $C_I/C_N$ & $+1.5$ & $C_I$ & $+0.0126$ & $C_I^\dagger$ \\
\bottomrule
\end{tabular}%
}
\caption{Expected and observed steering directions.
$T/E$ denote truth/error, $I/N$ isolation/non-isolation,
and $C_I/C_N$ their corresponding contexts.
$\Delta p=p_{\mathrm{Pos}}-p_{\mathrm{Neg}}$.$\dagger$ marks probability gap truly inconsistent with the intended effect.
}
\label{tab:steering-direction-miss}
\end{table}

\begin{table}[t!]
\centering
\small
\setlength{\tabcolsep}{3pt}
\begin{tabular}{@{}lccccc@{}}
\toprule
\textbf{Dataset}
& \textbf{Layer}
& \shortstack{$\boldsymbol{\alpha}$\\(tru./err.)}
& \textbf{tru.}
& \textbf{err.}
& $\boldsymbol{\Delta}$ \\
\midrule
CSQA
& 1  & \underline{$+1/-1$}
& 69.12 & \textbf{72.00} & $+2.88$ \\
MMLU
& 1  & \underline{$+1.5/-1.5$}
& 62.44 & \textbf{64.56} & $+2.12$ \\
LIAR-Raw
& 1  & $-1.5/+1.5$
& 21.84 & \textbf{23.04} & $+1.20$ \\
HaluEval
& 1  & $-1.5/+1.5$
& 56.60 & \textbf{58.92} & $+2.32$ \\
Factor-E.
& 15 & $-1.5/+1.5$
& 72.68 & \textbf{76.60} & $+3.92$ \\
\bottomrule
\end{tabular}
\caption{Average accuracy (\%) under \textbf{error direction}. \underline{Underlined} entries mark sign misalignment. Actual probability gap is shown in Appendix~\ref{app: prob_gap}. Table~\ref{tab:steering-direction-miss-tru-err}. $\Delta$ denotes err.~minus tru.~accuracy in percentage points. }
\vspace{-5pt}
\label{tab:asy-2}
\end{table}

\begin{table}[t]
\centering
\resizebox{\columnwidth}{!}{%
\begin{tabular}{lccccc}
\toprule
\textbf{Dataset (Layer)}
& \textbf{Pos./Neg.}
& $\boldsymbol{\alpha}$
& \textbf{Expected}
& $\boldsymbol{\Delta p}$
& \textbf{Observed} \\
\midrule
\multirow{2}{*}{CSQA (1)}
& $T/E$ & $+1$ & $T$ & $-0.0138$ & $E$ \\
& $E/T$ & $-1$ & $T$ & $+0.0138$ & $E$ \\
\midrule
\multirow{2}{*}{MMLU (1)}
& $T/E$ & $+1.5$ & $T$ & $-0.0214$ & $E$ \\
& $E/T$ & $-1.5$ & $T$ & $+0.0214$ & $E$ \\
\bottomrule
\end{tabular}%
}
\caption{Expected and observed steering directions on the validation set.
$T/E$ denote truth/error.
$\Delta p=p_{\mathrm{Pos}}-p_{\mathrm{Neg}}$.}
\label{tab:steering-direction-miss-tru-err}
\end{table}


\section{More Details of Error Analysis}
\label{app: err-ana}

\begin{figure}[t!]
    \centering
    \includegraphics[width=\columnwidth]{pic/err_ana/liaraw_cv_cev_error_prediction_pies}
    \caption{Liar-RAW}
    
    \vspace{0.5em}
    \includegraphics[width=\columnwidth]{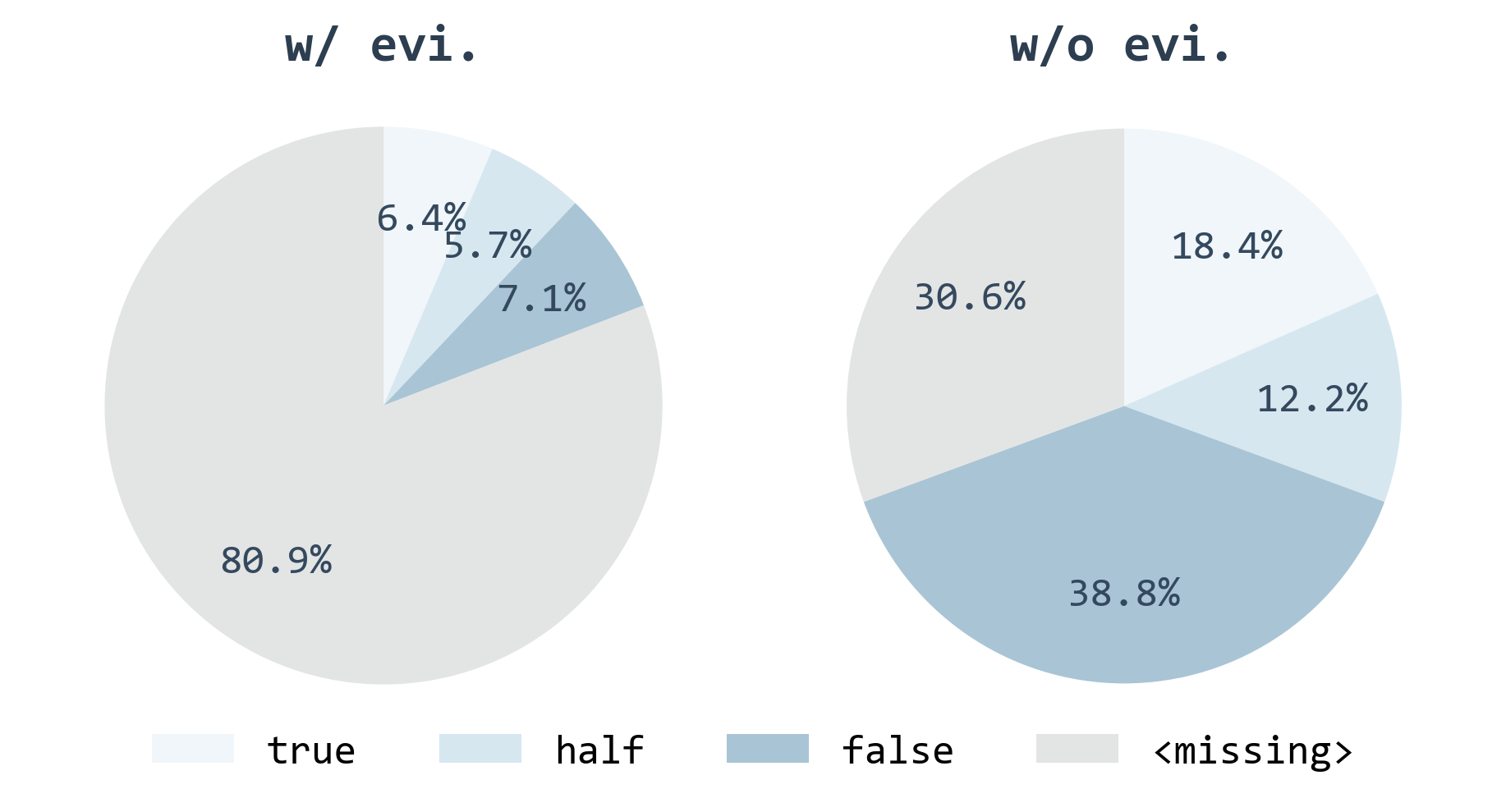}
    \caption{RAWFC}
    
    \caption{Error prediction distributions on LIAR-Raw and RAWFC.}
    \label{fig:rq5-5}
\label{fig:overall-pie}
\end{figure}

\begin{figure*}[t!]
    \centering
    \begin{subfigure}[t]{0.49\textwidth}
        \centering
        \includegraphics[width=\linewidth]{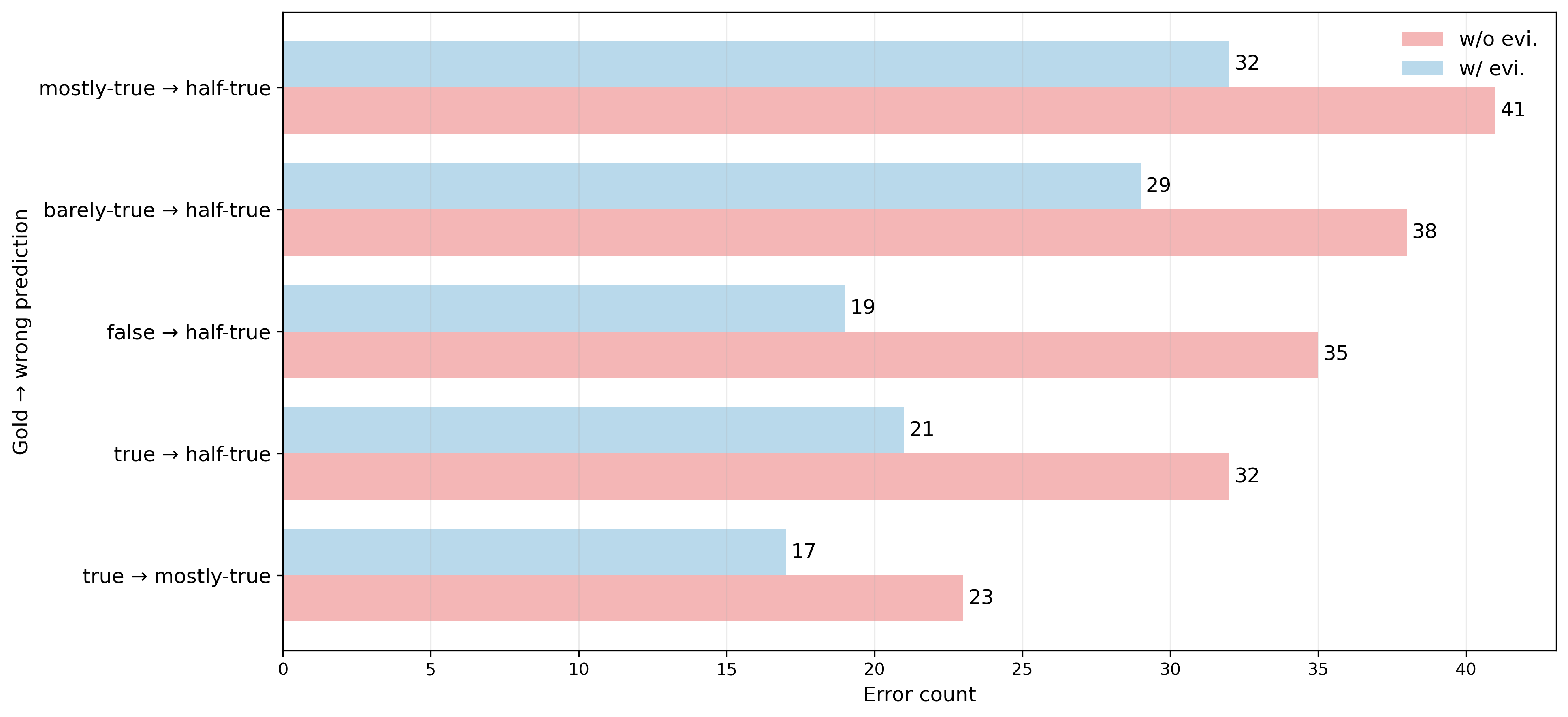}
        \caption{LIAR-Raw}
        \label{fig:liaraw-top-error-tiers}
    \end{subfigure}
    \hfill
    \begin{subfigure}[t]{0.49\textwidth}
        \centering
        \includegraphics[width=\linewidth]{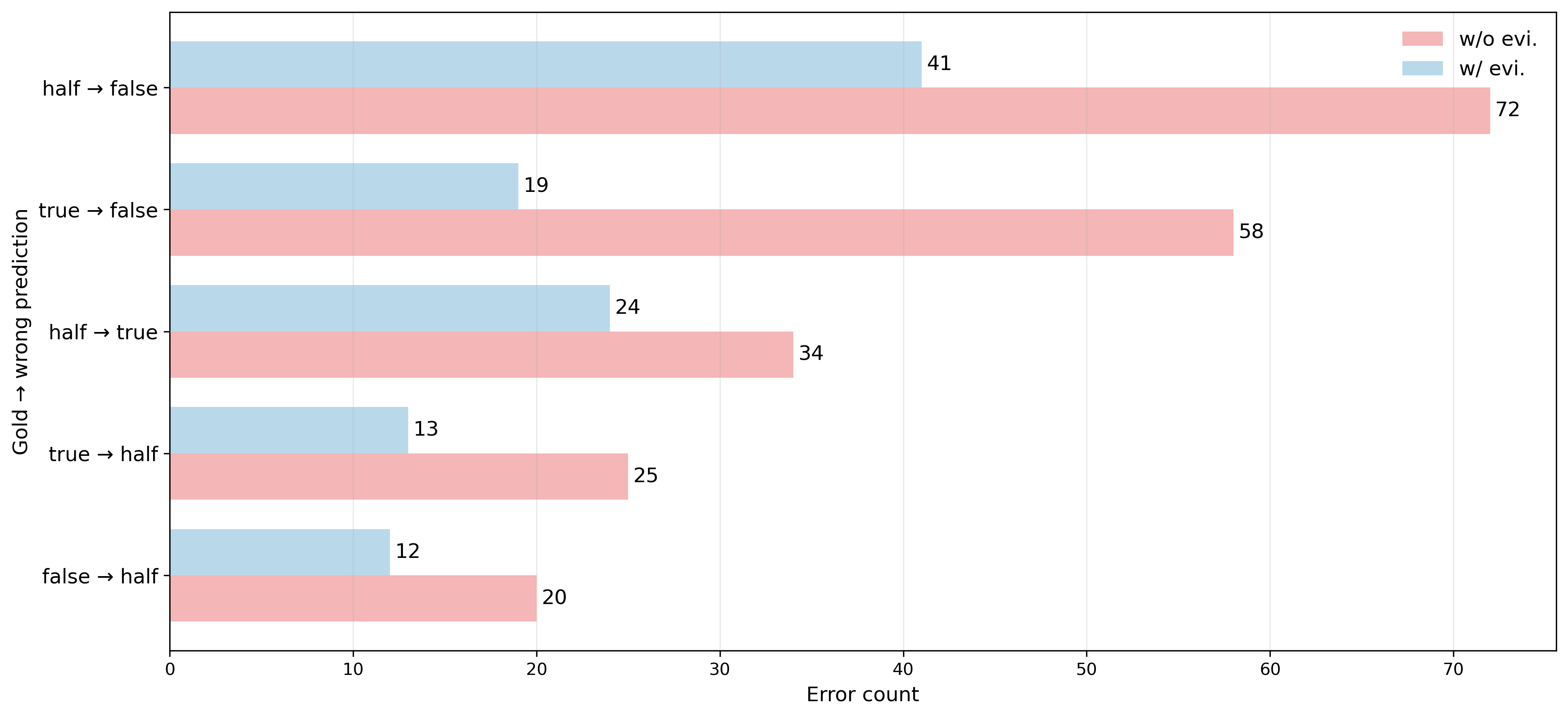}
        \caption{RAWFC}
        \label{fig:rawfc-top-error-tiers}
    \end{subfigure}

    \caption{Top-5 tiers gold-error transition on LIAR-Raw and RAWFC.}
    \label{fig:rq5-6}
\end{figure*}

The full error prediction distributions are shown in Figure~\ref{fig:overall-pie}, and the top-5 tiers gold-error transition is shown in Figure~\ref{fig:rq5-6}.

We further examine counterintuitive cases where the model answers correctly using internal knowledge but fails when given external evidence in CoT. First, we define nine error types across three stages: evidence input, evidence interpretation and reasoning, and final output, as shown in Table~\ref{tab:external-evidence-errors}. Then, we use the GPT-5.6 Sol API followed by manual review to label the error type. 

\begin{table*}[t]
\centering
\begin{tabular}{lll}
\toprule
\textbf{Stage} & \textbf{Code} & \textbf{Error Type} \\
\midrule
\multirow{2}{*}{Evidence input}
& R1 & Irrelevant or misaligned retrieved evidence \\
& R2 & Incomplete evidence or insufficient verification \\
\midrule
\multirow{4}{*}{Evidence interpretation and reasoning}
& U & Treating lack of support as refutation \\
& S & Semantic misinterpretation \\
& O & Unsupported inference \\
& H & Introducing information absent from the input \\
\midrule
\multirow{3}{*}{Final output}
& C & Label calibration error \\
& A & Rationale--answer inconsistency \\
& F & Invalid label or parsing failure \\
\bottomrule
\end{tabular}
\caption{Taxonomy of errors in cases where the model answers correctly using internal knowledge but fails with external evidence.}
\label{tab:external-evidence-errors}
\end{table*}

\begin{table*}[t]
\centering
\begin{tabular}{llcc}
\toprule
\textbf{Code} & \textbf{Error Type}
& \textbf{LIAR-Raw ($n=25$)}
& \textbf{RAWFC ($n=27$)} \\
\midrule
\multicolumn{4}{l}{\textit{Evidence input}} \\
R1 & Irrelevant or misaligned retrieved evidence & 11 & 2 \\
R2 & Incomplete evidence or insufficient verification & 8 & 15 \\
\midrule
\multicolumn{4}{l}{\textit{Evidence interpretation and reasoning}} \\
U & Treating lack of support as refutation & 6 & 8 \\
S & Semantic misinterpretation & 6 & 11 \\
O & Unsupported inference & 6 & 7 \\
H & Introducing information absent from the input & 4 & 3 \\
\midrule
\multicolumn{4}{l}{\textit{Final output}} \\
C & Label calibration error & 7 & 0 \\
A & Rationale--answer inconsistency & 0 & 2 \\
F & Invalid label or parsing failure & 2 & 1 \\
\bottomrule
\end{tabular}
\caption{Error type counts in cases where the model answers correctly using internal knowledge but fails with external evidence. }
\label{tab:external-evidence-error-counts}
\end{table*}

Table~\ref{tab:external-evidence-error-counts} identifies retrieved evidence as the most common source of failure: 36 of 52 cases contain problematic evidence. LIAR-Raw primarily suffers from irrelevant or misaligned evidence (R1: 11 cases), whereas RAWFC predominantly involves relevant but incomplete evidence (R2: 15 cases).

On LIAR-Raw, irrelevant or incomplete evidence leads the model to treat missing support as refutation (U: 6 cases), or to fill evidence gaps with internal knowledge or unsupported inferences (O/H: 10 cases). Another seven cases identify the correct veracity direction but select the wrong degree on the six-level scale (C).

On RAWFC, incomplete evidence produces errors in opposite directions: the model either labels unverified claims as false (U: 8 cases), violating the instruction to assign half when verification is insufficient, or extrapolates partial support to the entire claim (O/H: 10 cases). In five additional cases, the model assigns half as instructed—a reasonable judgment given the supplied evidence, despite disagreement with the gold label.

\end{document}